\documentclass[11pt,a4paper]{article}
\usepackage{fontspec,xcolor,geometry,amsmath,amssymb,graphicx,booktabs,array,adjustbox,fix-cm}
\usepackage{xurl,float,placeins}
\definecolor{refcolor}{RGB}{22,74,106}
\usepackage[unicode,colorlinks=true,urlcolor=refcolor,linkcolor=refcolor,bookmarksnumbered=false]{hyperref}
\hypersetup{pdftitle={LingDT-Decision-Extract: Unified Multi-granularity Learning for Direct Decision Models},pdfsubject={English edition},pdfauthor={Wenzhe Gu, Jiawei Liu, Shaokang Dong, Jingze Song, Longfei Liao, Hongwei Yuan, Shangge Liu, Yukun Chen, Minjin Xie, Ziting Li, Minghang Deng, Xiyang Du, Xianhui Lin, Qian Feng, Borui Kang, Weihong Lin, Peng Zhang}}
\begin{document}
\fontsize{10.7}{14}\selectfont
{\centering\parskip=0pt\bfseries\fontsize{18}{22}\selectfont
LingDT-Decision-Extract:\par
Unified Multi-granularity Learning for Direct Decision Models\par\vskip9pt
\fontsize{10.6}{13.4}\selectfont Wenzhe Gu\textsuperscript{1}, Jiawei Liu\textsuperscript{1}, Shaokang Dong\textsuperscript{1}, Jingze Song\textsuperscript{1}, Longfei Liao\textsuperscript{1}, Hongwei Yuan\textsuperscript{1},\par
Shangge Liu\textsuperscript{2}, Yukun Chen\textsuperscript{1}, Minjin Xie\textsuperscript{1}, Ziting Li\textsuperscript{1}, Minghang Deng\textsuperscript{1}, Xiyang Du\textsuperscript{1},\par
Xianhui Lin\textsuperscript{1}, Qian Feng\textsuperscript{3}, Borui Kang\textsuperscript{2}, Weihong Lin\textsuperscript{1,†}, Peng Zhang\textsuperscript{1,†}\par\vskip4pt
\normalfont\fontsize{9.5}{12.2}\selectfont
\textsuperscript{1} Ant Digital Technology, Hangzhou, China\par
\textsuperscript{2} State Key Laboratory of Novel Software Technology, Nanjing University, China\par
\textsuperscript{3} College of Computer Science and Technology, Zhejiang University\par
\textsuperscript{†} Corresponding authors: Weihong Lin and Peng Zhang.\par}\vskip5pt
\pdfbookmark[0]{Abstract}{bm-sec-abstract}
\section*{\hypertarget{sec-abstract}{}Abstract}
Direct decision models based on candidate matching operate over answer options explicitly specified in the input. Information extraction under dynamic schemas poses a fundamentally different problem: the model must determine not only whether the source text contains a match for a given target, but also how many matching spans exist and where they occur. We introduce LingDT-Decision-Extract, which extends candidate matching to token-level membership prediction. We develop competitive and non-competitive decision heads: the former assigns each token to at most one target, whereas the latter accommodates overlapping spans across targets. Both recover source spans after a single backbone forward pass. Building on this extension, we investigate whether sequence-level judgment and token-level localization benefit from jointly learning a decision-layer matching function. Under non-competitive inside–outside (IO) labeling, we compare UniDecision, which unifies the query and key projections across granularities, with SepDecision, which uses task-specific decision heads. With extraction-only supervised fine-tuning, SepDecision achieves higher extraction Macro-F1 on three of four backbones; introducing sequence-level supervision reverses the ranking on all three. Averaged equally across the four backbones, UniDecision moves from a deficit of 1.88 percentage points to an advantage of 3.27 points. To further strengthen extraction in the jointly trained models, we propose Structured Decision Post-Training (SDPT), which first optimizes the quality of complete extraction predictions through reward-guided learning and then refines local membership decisions using a teacher's label distributions. Relative to joint supervised fine-tuning, SDPT improves extraction Macro-F1 and Micro-F1 by an average of 3.24 and 3.01 percentage points, respectively, across eight configurations of the 4B and Tiny backbones. Although both stages train exclusively on extraction data and select models according to extraction performance, mean single-choice accuracy also improves in all eight configurations, with an average gain of 0.57 percentage points.\par
\textbf{Keywords:} Direct decision models; information extraction; multi-granularity joint learning; structured decision post-training; cross-granularity transfer.\par
\textbf{Open model:} \href{https://huggingface.co/antdigital-ai/LingDT-Decision-Extract-4B}{LingDT-Decision-Extract-4B} (4B SepDecision with BIO labeling).\par
\FloatBarrier
\pdfbookmark[0]{1 Introduction}{bm-sec-1}
\section*{\hypertarget{sec-1}{}1 Introduction}
Autoregressive large language models (LLMs) provide a unified formulation for a remarkably diverse range of language tasks: regardless of the task objective or output format, predictions can be expressed as conditional text generation. The appeal of this formulation is that a single token-prediction objective can support tasks as different as classification and multi-field extraction. Yet a unified approach to language tasks need not be synonymous with text generation. Text classification, intent recognition, ordinal assessment, and information extraction (IE) all require semantic judgments conditioned on the input and a task definition. In source-grounded IE, for example, generative methods can flexibly specify extraction targets through natural language instructions and field schemas (\hyperlink{ref-28}{Lu et al., 2022}; \hyperlink{ref-45}{Wang et al., 2023}). However, even when the answer is a span drawn directly from the input, a generative model must produce the tokens that constitute the field value. If the same value occurs more than once, the generated string alone does not identify the intended occurrence. The structure of these tasks suggests an alternative route to unification: retain the flexibility of natural language task definitions, but predict candidate distributions or locate source spans directly.\par
Recent direct decision models, exemplified by Jev and Kev, take the former approach (\hyperlink{ref-03}{Almeida, 2026}; \hyperlink{ref-33}{Palmer, 2026}). They encode candidate options and their natural language definitions together with the input, using the resulting contextual representations to predict a distribution over the candidates. The distribution can be read out as a single choice (Choice), the probability of an affirmative answer (Noul), or an expected ordinal rating (Score), without autoregressively generating answer text. The candidate set can vary across inputs, but the possible answers must be explicitly enumerated. Source-grounded IE presents a different kind of decision problem. A schema specifies semantic categories or fields, which we collectively refer to as extraction targets; dynamic schemas allow these targets to vary from one instance to another. Even for fixed field definitions, the model must infer whether matching spans occur, how many there are, and their positions in the source. Extending direct decision models to this setting therefore requires expanding their prediction space from explicit candidates to a variable number of source spans.\par
Several strands of prior work have already explored direct prediction and unified modeling for language understanding. USM formulates multiple IE tasks as semantic matching (\hyperlink{ref-27}{Lou et al., 2023}), UniEX casts them as span prediction (\hyperlink{ref-36}{Ping et al., 2023}), and GLiNER2 brings entity recognition, text classification, and hierarchical extraction together in a single model (\hyperlink{ref-48}{Zaratiana et al., 2025}). More recent direct decision models have also begun to incorporate information extraction (\hyperlink{ref-35}{Perplexity, 2026}; \hyperlink{ref-25}{Liquid AI, 2026}). A shared encoder, however, does not necessarily imply that classification and extraction learn a common decision function. Starting from the candidate-matching mechanism of causal language models, we investigate how sequence-level judgment and source localization can jointly learn semantic matching at the decision layer. In particular, we ask how introducing sequence-level supervision changes the relative extraction performance of unified and task-specific decision architectures.\par
Although candidate selection and source-grounded extraction differ in their prediction units and output structures, both depend on matching input content against natural language definitions. Choice, Noul, and Score assess how well the input as a whole matches the candidate definitions; we call these tasks sequence-level decisions. IE, by contrast, requires the model to identify which source tokens satisfy each extraction target. We formulate this as token-level decision-making. Rather than enumerate all possible source intervals, the token-level designs introduced below predict membership at each position and reconstruct spans by grouping contiguous tokens assigned to the same target.\par
Motivated by this common semantic foundation, we introduce \textbf{LingDT-Decision-Extract}, a framework that extends explicit sequence-level candidate decisions to token-level extraction with dynamic schemas through Decision Granularity Expansion. Kev jointly encodes the input and candidate definitions, producing a candidate distribution from match scores between a global decision representation and the candidate representations (\hyperlink{ref-33}{Palmer, 2026}). Adapting this mechanism to source localization raises two questions: which targets does each source token satisfy, and may a single token satisfy more than one target?\par
A natural starting point is to treat membership prediction at each token as a candidate selection problem. We therefore develop a competitive decision head, which compares the matching scores of all extraction targets and a null class at every source position, selecting exactly one label. The null class indicates that the token belongs to none of the targets. In our input layout, target definitions follow the source text. Causal masking consequently prevents the representation of an early source token from directly attending to subsequent tokens or the target definitions. To make global information available on the query side, the competitive head augments each token query with a projection of the global decision representation at the end of the sequence (the DECIDE state).\par
The assumption of mutually exclusive target membership is not always appropriate. With a dynamic schema, two fields may refer to the same span or to partially overlapping spans. We address this limitation with a non-competitive decision head that replaces competition across targets with independent membership decisions for each target. Because the target representations occur after the source, they can incorporate information from the entire source text. The head uses target representations as queries and source-token representations as keys to score each target–token pair. A token can thus be assigned to multiple targets. Both designs preserve the prefill-only inference paradigm of direct decision models: a single backbone forward pass suffices to predict membership at all positions in parallel and subsequently recover source spans.\par
This expansion also raises a broader architectural question. If candidate prediction and source localization use separate heads, the two sources of supervision can jointly shape the backbone representations, while their decision-layer matching functions are optimized separately. Sequence-level supervision teaches the model to assess the compatibility of the entire input with candidate definitions; token-level supervision identifies the positions that satisfy extraction targets. Both require understanding natural language definitions, suggesting that their semantic supervision may be complementary. Based on this hypothesis, we propose \textbf{UniDecision}, a unified decision framework in which the two granularities jointly learn a semantic matching function while retaining their respective output rules. We train two instances of UniDecision initialized from the Kev-style decision model, one with a competitive extraction head and the other with a non-competitive head. Within each instance, both granularities optimize the same pair of query and key projections. There are also reasons to favor specialization: a local distinction that matters little to a sequence-level judgment may determine the exact boundary of an extracted span. \textbf{SepDecision} therefore uses task-specific decision heads that allow each granularity to develop a matching function suited to its prediction objective. A comparison of the final jointly trained models alone cannot establish whether a performance difference was already present under extraction-only supervised fine-tuning (SFT). To investigate this, we compare the two architectures in their non-competitive IO (inside–outside) configurations under both extraction-only SFT and multi-granularity joint SFT.\par
Multi-granularity joint learning extends the capabilities of direct decision models, but broader task coverage does not automatically translate into better performance on every task. Even an architecture that outperforms an alternative after joint training can underperform its own extraction-only counterpart. We therefore investigate how to improve the extraction capability of jointly trained models while preserving candidate decisions. A key challenge in extraction is the mismatch between local labeling errors and the quality of the final structured prediction. Under strict span matching, misclassifying a single boundary token can invalidate an otherwise correct span. We propose Structured Decision Post-Training (SDPT) to bridge these levels of supervision. Its first stage applies reward-guided optimization: for a given input, it samples and decodes a group of complete label assignments and updates the decision policy according to the relative quality of the resulting extractions (\hyperlink{ref-42}{Shao et al., 2024}). Because all local actions in a sampled assignment receive the same relative advantage, however, this signal gives limited guidance about which label should be preferred at a particular position. A second, teacher-guided distillation stage addresses this limitation by using the teacher's label distributions at selected prediction units to refine the student's local decisions (\hyperlink{ref-17}{Hinton et al., 2015}; \hyperlink{ref-01}{Agarwal et al., 2024}). Both stages train exclusively on IE data and select models based on extraction performance. This setting also allows us to examine whether post-training focused on token-level localization transfers to sequence-level single-choice prediction. \hyperlink{fig-1}{Figure 1} provides an overview of our approach.\par
We conduct experiments on four language-model backbones: Qwen3.5-4B, Qwen3.5-9B, Qwen3.5-27B, and Ling-3.0-Tiny. After joint SFT, 4B UniDecision with non-competitive IO labeling achieves 80.13 Macro-F1 and 76.93 Micro-F1 on extraction, surpassing the evaluated Qwen3.5-27B generative baseline on both metrics. The 27B instance reaches 84.02 extraction Macro-F1 and 88.17\% mean single-choice accuracy, the latter exceeding all evaluated external single-choice baselines. Competitive UniDecision achieves higher extraction Macro-F1 than its non-competitive counterpart on all four backbones, while the latter can express cross-target span overlap. In the non-competitive IO comparison, the relative ordering of UniDecision and SepDecision reverses on the 4B, 27B, and Tiny backbones when sequence-level supervision is introduced. Averaged over all four backbones, UniDecision moves from a 1.88-point deficit relative to SepDecision under extraction-only SFT to a 3.27-point advantage under joint SFT; its mean single-choice accuracy under joint SFT is 0.25 points lower. Relative to joint SFT, the full SDPT procedure yields average gains of 3.24 and 3.01 points in extraction Macro-F1 and Micro-F1, respectively, across eight 4B and Tiny configurations. Mean accuracy across twelve single-choice benchmarks improves in every configuration, with an average gain of 0.57 points.\par
\begin{figure}[!htbp]\centering\hypertarget{fig-1}{}\includegraphics[width=1.0\linewidth,height=0.79\textheight,keepaspectratio]{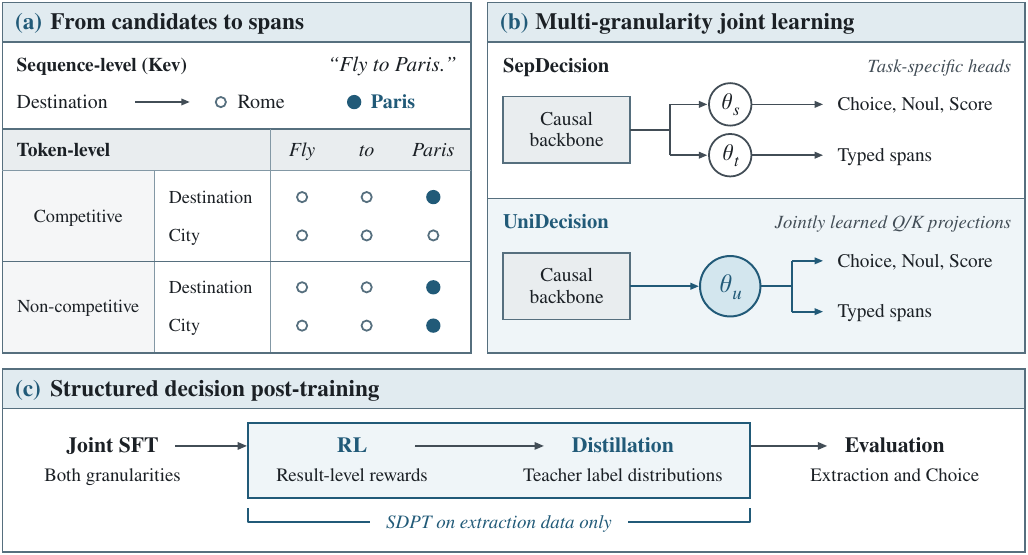}\par\vskip4pt
{\parskip=0pt\fontsize{9.5}{12}\selectfont \raggedright \textbf{Figure 1.} Overview of LingDT-Decision-Extract. (a) In the example “Fly to Paris.”, filled circles indicate a selected candidate or membership of a source token in the target associated with its row. The two extraction heads are trained separately; the non-competitive design allows Paris to belong to both Destination and City. (b) Under non-competitive IO labeling, SepDecision uses task-specific heads, whereas UniDecision jointly learns the query and key projections across the two granularities, retaining distinct output rules. (c) Starting from joint SFT, reinforcement learning (RL) and teacher-guided distillation are performed sequentially using only extraction data, followed by evaluation of extraction and single-choice performance.\par}\end{figure}
Our contributions are threefold.\par
\textbf{(1) Direct Decision Capability Expansion.} We introduce LingDT-Decision-Extract, extending explicit candidate decisions to source-grounded information extraction under dynamic schemas through Decision Granularity Expansion. Building on Kev-style candidate matching, we develop competitive and non-competitive decision heads that implement, respectively, mutually exclusive token labeling and independent target membership prediction. Both recover a variable number of source spans in a single backbone forward pass; the latter additionally supports cross-target overlap.\par
\textbf{(2) Unified Decision Framework and Multi-granularity Joint Learning.} We propose UniDecision, extending multi-granularity learning beyond the backbone to jointly optimize the semantic matching function at the decision layer while preserving task-specific output constraints. Under non-competitive IO labeling, SepDecision yields higher extraction Macro-F1 on three of four backbones in extraction-only SFT, whereas UniDecision leads on all four in joint SFT. This reversal reveals that the relative suitability of the two architectures for localization depends on the composition of their training tasks.\par
\textbf{(3) Structured Decision Post-Training.} We propose SDPT, a two-stage post-training framework for parallel label prediction that first optimizes the quality of complete extraction outputs and then refines local membership decisions using a teacher's label distributions. Both stages train exclusively on extraction data, with model selection based only on extraction performance. Across all eight configurations of the 4B and Tiny backbones, SDPT improves extraction Macro-F1, extraction Micro-F1, and mean single-choice accuracy relative to joint SFT, providing empirical evidence of positive transfer from token-level localization to sequence-level single-choice prediction.\par
\FloatBarrier
\pdfbookmark[0]{2 Related Work}{bm-sec-2}
\section*{\hypertarget{sec-2}{}2 Related Work}
\pdfbookmark[1]{2.1 Generative Information Extraction}{bm-sec-2-1}
\subsection*{\hypertarget{sec-2-1}{}2.1 Generative Information Extraction}
Generative information extraction typically conditions on source text and a task description and produces a textual sequence containing the extracted information. When prompting an LLM for extraction, the prompt may specify field definitions, value constraints, an output format, and a small set of examples. SPIRES constructs schema-conditioned prompts and recursively extracts nested fields, enabling zero-shot knowledge extraction (\hyperlink{ref-06}{Caufield et al., 2024}). At inference time, new extraction targets can be introduced by modifying the prompt.\par
TANL reformulates entity recognition, relation extraction, and event extraction as translation between augmented natural languages, inserting markers into the source to express entity boundaries and relations (\hyperlink{ref-34}{Paolini et al., 2021}). UIE introduces a Structured Extraction Language (SEL) to represent output structures and a Structural Schema Instructor (SSI) to specify extraction targets (\hyperlink{ref-28}{Lu et al., 2022}).\par
Instruction tuning incorporates task descriptions and extraction outputs into supervised training examples. \hyperlink{ref-20}{Jiao et al. (2023)} fine-tune ODIE on InstructIE for on-demand information extraction with tabular outputs. InstructUIE jointly fine-tunes multiple IE tasks expressed as instruction-following examples (\hyperlink{ref-45}{Wang et al., 2023}). GoLLIE incorporates detailed annotation guidelines into training and improves zero-shot performance on the evaluated unseen IE tasks (\hyperlink{ref-40}{Sainz et al., 2024}).\par
When a generated field value appears multiple times in the source, identifying the corresponding occurrence requires an additional step. TANL, for instance, aligns generated text stripped of its augmentation markers with the source text to map its predictions back to the input (\hyperlink{ref-34}{Paolini et al., 2021}). For values corresponding to contiguous source spans, an alternative is to predict token membership directly and recover span boundaries without generating the field values autoregressively.\par
\pdfbookmark[1]{2.2 Discriminative Information Extraction: From Fixed Labels to Dynamic Schemas}{bm-sec-2-2}
\subsection*{\hypertarget{sec-2-2}{}2.2 Discriminative Information Extraction: From Fixed Labels to Dynamic Schemas}
Discriminative extraction predicts labels for source positions or assigns scores directly to boundaries or candidate spans. Conditional random fields model dependencies between labels (\hyperlink{ref-21}{Lafferty et al., 2001}); subsequent work combines them with bidirectional recurrent networks to exploit contextual representations (\hyperlink{ref-22}{Lample et al., 2016}; \hyperlink{ref-30}{Ma and Hovy, 2016}). Among span-based extraction methods built on pretrained models such as BERT (\hyperlink{ref-11}{Devlin et al., 2019}), SpERT jointly extracts entities and relations (\hyperlink{ref-12}{Eberts and Ulges, 2020}), while DyGIE++ uses dynamic span graphs to model cross-sentence relationships (\hyperlink{ref-44}{Wadden et al., 2019}). GlobalPointer scores pairs of span endpoints for each entity type (\hyperlink{ref-43}{Su et al., 2022}). In fixed-label models, the output categories are predetermined during training, making it difficult to extend the recognition scope at inference simply by providing a new type description.\par
Taking type definitions as input makes it possible to specify new extraction requirements at prediction time. MRC-NER casts entity descriptions as queries and identifies entities by predicting and matching answer endpoints (\hyperlink{ref-23}{Li et al., 2020a}). Encoding each query separately with the source, however, repeatedly processes the same text. The Chinese UIE model in PaddleNLP (hereafter UIE-Pointer) uses ERNIE to predict span endpoints and can construct subqueries from preceding results for hierarchical extraction (\hyperlink{ref-32}{PaddleNLP, 2022}). This is distinct from the UIE framework of \hyperlink{ref-28}{Lu et al. (2022)}, which generates SEL sequences to express extraction outputs.\par
Jointly encoding multiple target definitions and source text can avoid repeated per-type encoding. USM represents extraction structures through directed links between tokens and associates them with labels through label-to-token and token-to-label links (\hyperlink{ref-27}{Lou et al., 2023}). UniEX unifies span detection, classification, and association as schema-guided span prediction (\hyperlink{ref-36}{Ping et al., 2023}). These methods primarily investigate unification across extraction tasks.\par
Joint intent detection and slot filling have long linked sentence-level judgment with token-level prediction. Slot-Gated uses a gating mechanism to condition token-level slot predictions on intent context (\hyperlink{ref-15}{Goo et al., 2018}). SlotRefine follows a two-pass non-autoregressive approach, using initial slot labels from the first pass to refine label consistency in the second (\hyperlink{ref-46}{Wu et al., 2020}). Both primarily address predefined intent and slot inventories.\par
GLiNER matches type representations with candidate span representations within a prescribed width, allowing previously unseen entity types to be specified at inference (\hyperlink{ref-47}{Zaratiana et al., 2024}). GLiNER2.5 instead localizes candidate spans through boundary prediction (\hyperlink{ref-31}{Newhauser and Zaratiana, 2026}).\par
Under dynamic schemas, GLiNER2 performs entity recognition and text classification in a single encoder forward pass. Entity recognition scores the dot product between span and type representations, whereas text classification uses a classification head to score label representations (\hyperlink{ref-48}{Zaratiana et al., 2025}). Mirror accommodates classification and extraction in a unified multi-span cyclic-graph prediction framework and analyzes the effect of pretraining task composition (\hyperlink{ref-50}{Zhu et al., 2023}). These approaches demonstrate the potential of a common encoder or structural representation. Our focus is complementary: can sequence-level judgment and token-level localization jointly learn the query and key projections of the decision head?\par
\pdfbookmark[1]{2.3 Direct Decision Models}{bm-sec-2-3}
\subsection*{\hypertarget{sec-2-3}{}2.3 Direct Decision Models}
Candidate decision models make predictions directly over the options, judgment criteria, or rating levels supplied with each input. Jev supports textual decision tasks including Choice, Noul, and Score (\hyperlink{ref-03}{Almeida, 2026}). Kev obtains a candidate distribution during prefill by matching a causal language model's global decision representation with the candidate representations (\hyperlink{ref-33}{Palmer, 2026}). The bidirectional-encoder variant of Laya scores candidates at their designated marker positions (\hyperlink{ref-09}{Convai Innovations, 2026}). GLiNER2.5-Decide, designed for classification, supports specifying candidate labels at inference time (\hyperlink{ref-13}{Fastino, 2026}). Narrow Decision Models investigate probability calibration across different output types (\hyperlink{ref-04}{Antunes et al., 2026}). GLiDE introduces bidirectional interaction in full-attention layers and trains on the predictive distributions of multiple teachers (\hyperlink{ref-02}{Allahyar et al., 2026}).\par
Some recent direct decision models also support source extraction. The locate operation of Perplexity Decider V1.3 returns field values, source intervals, and confidence scores (\hyperlink{ref-35}{Perplexity, 2026}); the Liquid d1.2 family also supports classification and extraction (\hyperlink{ref-25}{Liquid AI, 2026}). It is worth distinguishing output structure from the underlying prediction mechanism. Even models that return source intervals may obtain their field values in different ways. The preview release of Clairic predicts field values directly in one forward pass (\hyperlink{ref-07}{Cloudflare, 2026a}). Its updated version generates ordinary text and numerical fields autoregressively within each field, with generation proceeding in parallel across fields, while retaining source intervals and confidence scores (\hyperlink{ref-08}{Cloudflare, 2026b}).\par
Our work builds on Kev's candidate-matching mechanism, extending the objects being matched from entire sequences and candidate options to individual source tokens and extraction targets. We compare non-competitive IO configurations of UniDecision and SepDecision to investigate how their relative performance changes between extraction-only and joint training. We further examine the effect of extraction-focused post-training on single-choice prediction across multiple configurations of both architectures.\par
\FloatBarrier
\pdfbookmark[0]{3 Method}{bm-sec-3}
\section*{\hypertarget{sec-3}{}3 Method}
Let $s$, $i$, and $c$ denote the context, task instruction, and source text, respectively. The sequence of natural language definitions $D=(d_1,\ldots,d_K)$ varies in content and length across examples. For sequence-level decisions, $D$ enumerates the candidate answers; for information extraction, $D$ specifies the extraction targets, leaving the model to determine the matching spans and their number. In both cases, the definitions follow the source text in the input sequence:
\[
\begin{aligned}
X={}&[\mathrm{STATE}]\,s\,[\mathrm{BRANCH}]\,i\,[\mathrm{Q}] \!\; c\\
&[\mathrm{OPT}]\,d_1\,[/\mathrm{OPT}]\cdots[\mathrm{OPT}]\,d_K\,[/\mathrm{OPT}]\,[\mathrm{DECIDE}].
\end{aligned}
\]
Bracketed markers delimit the segments and the decision position, with architecture-specific encoding described in \hyperlink{sec-a-3}{Appendix A.3}. The causal backbone encodes $X$ to produce a sequence of hidden states $H=B(X;\theta_b)$, where $\theta_b$ denotes the trainable backbone parameters. Let $\theta$ denote the model parameters and $\widehat Y_r=f_{\theta,r}(X)$ the prediction at each granularity. Sequence-level decisions ($r=\mathrm{seq}$) return a class, probability, or rating according to the candidate distribution. Token-level decisions ($r=\mathrm{ext}$) return a set of spans $\widehat Y_{\mathrm{ext}}=\{(j_m,b_m,e_m)\}_{m=1}^{M}$, where $j_m\in\{1,\ldots,K\}$ is the target index and $[b_m,e_m)$ is a half-open character interval in the source. Each target can have zero, one, or multiple spans; the total number $M$ may be zero. We denote the ground-truth span set by $Y^*$. \hyperlink{fig-2}{Figure 2} illustrates both architectures and their training pipelines.\par
\begin{figure}[!htbp]\centering\hypertarget{fig-2}{}\includegraphics[width=1.0\linewidth,height=0.79\textheight,keepaspectratio]{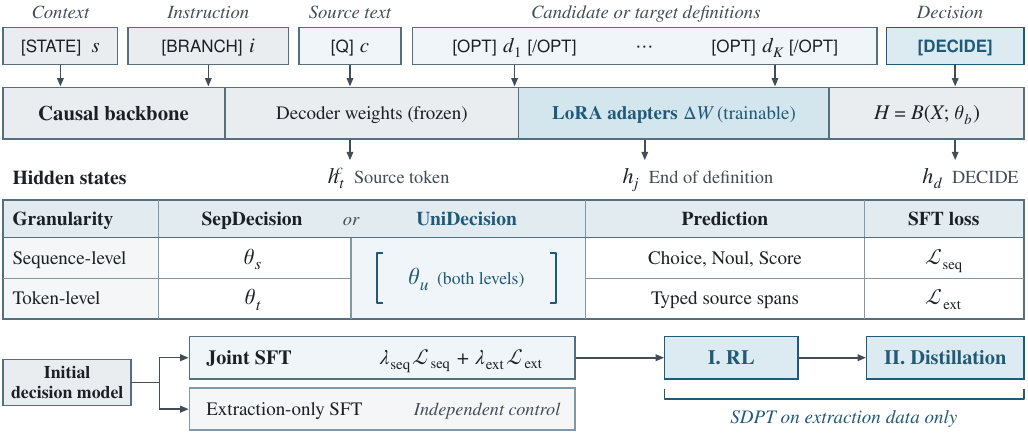}\par\vskip4pt
{\parskip=0pt\fontsize{9.5}{12}\selectfont \raggedright \textbf{Figure 2.} Multi-granularity decision architectures and training pipelines. In the LoRA fine-tuning example, the backbone weights are frozen and only the LoRA parameters and decision heads are updated. The two architectures are trained separately. For each configuration, extraction-only SFT and joint SFT start from the same decision model after sequence-level intermediate training. Only the jointly trained models proceed to reward-guided optimization and teacher-guided distillation.\par}\end{figure}
\pdfbookmark[1]{3.1 Kev: Direct Sequence-level Decision}{bm-sec-3-1}
\subsection*{\hypertarget{sec-3-1}{}3.1 Kev: Direct Sequence-level Decision}
Kev implements Choice, Noul, and Score through candidate matching (\hyperlink{ref-33}{Palmer, 2026}). The global decision representation is projected to form a query, and each candidate representation is projected to form a key. For two representations $a$ and $b$, we define a scaled dot-product matching function parameterized by $\vartheta$:
\[\hypertarget{eq-1}{}
s_{\vartheta}(a,b)=\frac{\phi_q(a)^\top\phi_k(b)}{\sqrt{d_p}}.\tag{1}
\]
Here, $\phi_q$ and $\phi_k$ denote the query and key (Q/K) projections of the decision head. Both produce $d_p$-dimensional vectors and are distinct from the backbone's self-attention projections.\par
Let $h_j$ be the hidden state at the end of the $j$-th candidate definition, and let $h_d$ be the hidden state at the DECIDE position. Placing DECIDE after all candidates allows $h_d$ to incorporate the source text and the full set of candidate definitions. Substituting $h_d$ and each candidate representation into \hyperlink{eq-1}{Eq. (1)} yields the score $z_j=s_\vartheta(h_d,h_j)$. Omitting temperature calibration for clarity, the inference-time candidate probabilities are obtained by softmax normalization:
\[
p_j=\frac{\exp(z_j)}{\sum_{k=1}^{K}\exp(z_k)},\qquad j=1,\ldots,K.
\]
Let $p_{\mathrm{true}}$ denote the probability of the affirmative option. Consider consecutive rating levels starting from zero, so that the $j$-th rating candidate has value $v_j=j-1$. The three outputs then take the form
\[
\hat y_{\mathrm{choice}}=\arg\max_{1\leq j\leq K}p_j,\qquad
\hat y_{\mathrm{noul}}=p_{\mathrm{true}},\qquad
\hat y_{\mathrm{score}}=\sum_{j=1}^{K}v_j\,p_j.
\]
Choice selects the highest-probability candidate, Noul returns the probability of the affirmative option, and Score returns the expected rating. All candidate scores are available after a single forward pass, so inference requires only prefill. \hyperlink{fig-3}{Figure 3} and \hyperlink{fig-4}{Figure 4} illustrate candidate selection and span localization, respectively.\par
\begin{figure}[!htbp]\centering\hypertarget{fig-3}{}\includegraphics[width=1.0\linewidth,height=0.79\textheight,keepaspectratio]{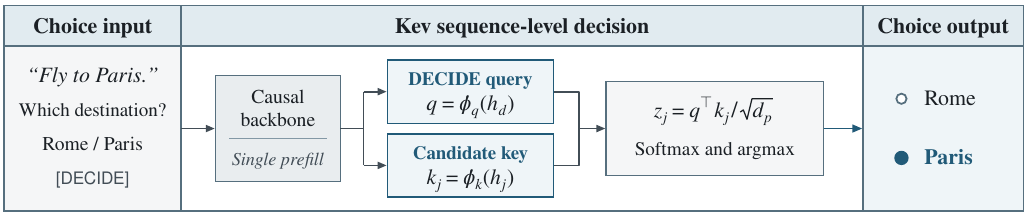}\par\vskip4pt
{\parskip=0pt\fontsize{9.5}{12}\selectfont \raggedright \textbf{Figure 3.} Kev-style sequence-level candidate decisions, illustrated with Choice. The query is obtained from the DECIDE representation, and the keys from the hidden states at the ends of the respective candidate definitions. Given “Fly to Paris.”, the model selects Paris rather than Rome as the destination.\par}\end{figure}
\pdfbookmark[1]{3.2 Direct Decision Capability Expansion}{bm-sec-3-2}
\subsection*{\hypertarget{sec-3-2}{}3.2 Direct Decision Capability Expansion}
\pdfbookmark[2]{Decision Granularity Expansion}{bm-sub-60}
\subsubsection*{Decision Granularity Expansion}
In \hyperlink{fig-3}{Figure 3}, Paris is one of the explicitly specified answer options. In contrast, when extracting information from the same sentence given the targets Destination and City, the model must locate Paris in the source and determine which of the two definitions it satisfies (\hyperlink{fig-4}{Figure 4}). We extend Kev's candidate prediction mechanism to token membership decisions, recovering a variable number of spans from contiguous positive labels rather than enumerating all candidate intervals.\par
Suppose the source contains $L$ tokens. Let $h_t^c$ denote the representation of source token $t$ and $h_j$ the representation at the end of extraction target definition $j$. Under causal masking, the later target representation $h_j$ has access to the complete source, whereas $h_t^c$ cannot attend to subsequent source tokens or the target definitions. The competitive design therefore augments token queries with context from the final DECIDE representation; the non-competitive design instead uses the target representations directly as queries. The two designs also differ in their output constraints, which determine whether a single token may belong to more than one target.\par
\pdfbookmark[2]{Competitive Token-level Decision}{bm-sub-63}
\subsubsection*{Competitive Token-level Decision}
Following Kev's candidate selection mechanism, the competitive decision head assigns each source token a single label chosen from the $K$ targets and a null class. The null class denotes non-membership in every target; the representation at the end of its definition $d_0$ is denoted by $h_0$. The definitions of all targets and the null class are projected into keys. To give the query access to the entire source and all target definitions, we add a projection of the global decision representation, $\phi_d(h_d)$, to the query at each source position:
\[\hypertarget{eq-2}{}
\begin{aligned}
q_t^{\mathrm{comp}}&=\phi_q(h_t^c)+\phi_d(h_d),\\
k_j^{\mathrm{comp}}&=\phi_k(h_j),\qquad j=0,\ldots,K,\\
z_{t,j}^{\mathrm{comp}}&=\frac{(q_t^{\mathrm{comp}})^\top k_j^{\mathrm{comp}}}{\sqrt{d_p}}.
\end{aligned}\tag{2}
\]
Expanding \hyperlink{eq-2}{Eq. (2)}, we can decompose the score as $z_{t,j}^{\mathrm{comp}}=s_{\vartheta}(h_t^c,h_j)+c_{d,j}$, where
\[
c_{d,j}=\frac{\phi_d(h_d)^\top\phi_k(h_j)}{\sqrt{d_p}}.
\]
The first term measures the compatibility of the token with the target definition. The second depends jointly on the global decision representation and the target representation. For a fixed input and target $j$, this global bias is constant across source positions. It can change the relative ranking of different targets at a given position, but cannot alter the difference between the pre-normalization scores of the same target at two positions.\par
At a fixed position $t$, we normalize across all extraction targets and the null class, obtaining $p_{t,:}^{\mathrm{comp}}=\operatorname{softmax}(z_{t,:}^{\mathrm{comp}})$, and predict $\hat y_t=\arg\max_j p_{t,j}^{\mathrm{comp}}$. Each token can therefore belong to at most one target. Contiguous tokens assigned to the same non-null target form a span.\par
\pdfbookmark[2]{Non-competitive Token-level Decision}{bm-sub-70}
\subsubsection*{Non-competitive Token-level Decision}
When spans associated with different targets share positions in the source, the competitive head cannot represent both simultaneously. Non-competitive UniDecision instead determines independently whether a token belongs to each target. Since target representations already incorporate the complete source text, they can serve directly as queries, with source-token representations as keys and no additional DECIDE projection:
\[\hypertarget{eq-3}{}
q_j^{\mathrm{ind}}=\phi_q(h_j),\quad
k_t^{\mathrm{ind}}=\phi_k(h_t^c),\quad
z_{j,t}^{\mathrm{ind}}=\frac{(q_j^{\mathrm{ind}})^\top k_t^{\mathrm{ind}}}{\sqrt{d_p}}.\tag{3}
\]
The resulting score is $z_{j,t}^{\mathrm{ind}}=s_{\vartheta}(h_j,h_t^c)$. Because the two projections are distinct, exchanging the inputs generally changes the score. For every target–token pair, we compute a membership probability and make a binary decision:
\[\hypertarget{eq-4}{}
p_{j,t}^{\mathrm{ind}}=\sigma(z_{j,t}^{\mathrm{ind}}),\qquad
\hat y_{j,t}^{\mathrm{ind}}=\mathbb I(p_{j,t}^{\mathrm{ind}}>0.5).\tag{4}
\]
Here, $\sigma$ is the sigmoid function and $\mathbb I$ is the indicator function. All targets use the same pair of projections in \hyperlink{eq-3}{Eq. (3)}, but their membership probabilities are thresholded independently in \hyperlink{eq-4}{Eq. (4)}. As a result, a token may be assigned to multiple targets.\par
For a given target, predicted labels 1 and 0 are denoted as I (inside) and O (outside), respectively. Each maximal contiguous run of I labels is decoded into one span. An all-O sequence yields no prediction for that target. Mapping the decoded span back to source character offsets produces a tuple $(j,b,e)$.\par
In \hyperlink{fig-4}{Figure 4}, the characters of “Fly to Paris.” are indexed from zero, so that Paris corresponds to the interval $[7,12)$. If Destination and City have indices 1 and 2, respectively, the competitive head returns only $(1,7,12)$, whereas the non-competitive head returns both $(1,7,12)$ and $(2,7,12)$.\par
\begin{figure}[!htbp]\centering\hypertarget{fig-4}{}\includegraphics[width=1.0\linewidth,height=0.79\textheight,keepaspectratio]{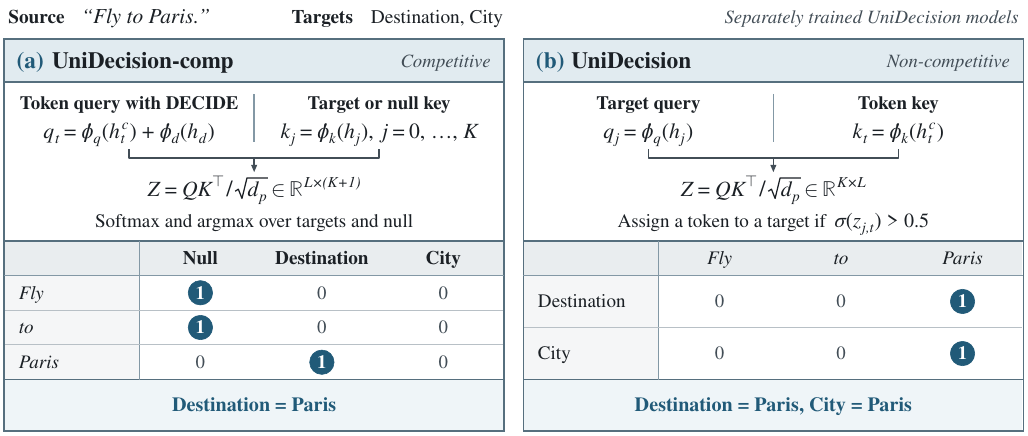}\par\vskip4pt
{\parskip=0pt\fontsize{9.5}{12}\selectfont \raggedright \textbf{Figure 4.} Token membership prediction with competitive and non-competitive UniDecision. The two instances are trained separately, each using a common pair of Q/K projections across granularities. The competitive head (left) selects one target or the null class at each token; the non-competitive head (right) makes independent membership decisions, allowing Paris to be labeled as both Destination and City. Zero and one indicate non-membership and membership, respectively. The tokenization and prediction examples are illustrative.\par}\end{figure}
\pdfbookmark[2]{Span Representation and Decoding}{bm-sub-80}
\subsubsection*{Span Representation and Decoding}
The competitive and non-competitive heads compute $L(K+1)$ and $KL$ matching scores, respectively, giving both score matrices a size of $O(LK)$. Independent per-target prediction supports overlapping spans across targets. There are further representational considerations within a target: if two adjacent spans each contain one token, IO assigns two consecutive I labels and decoding merges them into one span. BIO, in contrast, uses B for a span's beginning, I for subsequent tokens, and O outside spans, allowing two consecutive B labels to separate the adjacent spans. Neither a single IO sequence nor a single BIO sequence can fully represent overlapping spans within the same target.\par
\pdfbookmark[1]{3.3 Unified Decision Framework and Multi-granularity Joint Learning}{bm-sec-3-3}
\subsection*{\hypertarget{sec-3-3}{}3.3 Unified Decision Framework and Multi-granularity Joint Learning}
\pdfbookmark[2]{UniDecision Framework}{bm-sub-83}
\subsubsection*{UniDecision Framework}
Sequence-level judgment and token-level localization both require an understanding of natural language definitions, providing a rationale for learning a common matching function. Nevertheless, local distinctions critical to span boundaries may be immaterial to a sequence-level decision. We investigate two architectures in light of this trade-off: UniDecision jointly learns the decision-layer matching function across both granularities, while SepDecision learns granularity-specific functions. Given backbone representations $H$, a UniDecision prediction can be expressed as
\[\hypertarget{eq-5}{}
\widehat Y_r=\mathcal R_r\!\left(\mathcal F_r(H;\mathcal M_{\theta_u},\eta_r)\right).\tag{5}
\]
Here, $\mathcal F_r$ computes scores using the unified matching mechanism $\mathcal M_{\theta_u}$ and may incorporate task-specific parameters $\eta_r$. The output rule $\mathcal R_r$ is task-dependent. For single-choice prediction, it selects the highest-scoring candidate by matching the global decision representation with candidate representations. For non-competitive extraction, it matches targets to tokens and reconstructs spans from the predicted membership labels.\par
\pdfbookmark[2]{Unified and Task-specific Decision Heads}{bm-sub-87}
\subsubsection*{Unified and Task-specific Decision Heads}
We instantiate $\mathcal M_{\theta_u}$ using \hyperlink{eq-1}{Eq. (1)}, with the unified parameters $\theta_u$ comprising the parameters of $\phi_q,\phi_k$. The competitive instance, UniDecision-comp, follows \hyperlink{eq-2}{Eq. (2)}; its additional projection $\phi_d$ is used only for extraction. When referring to specific experimental configurations, UniDecision denotes the non-competitive IO instance, which scores target–token pairs according to \hyperlink{eq-3}{Eq. (3)} and predicts membership using \hyperlink{eq-4}{Eq. (4)}. The Unified group in \hyperlink{sec-d-3}{Appendix D.3} includes both UniDecision variants.\par
To learn local interactions specific to span boundaries, SepDecision retains the Kev-style sequence-level decision head and uses a separate head for token-level prediction. The token-level head combines projected target and DECIDE representations, multiplies the resulting conditioning vector element-wise with the token projection, and computes label logits:
\[\hypertarget{eq-6}{}
\ell_{t,j}=W_o\operatorname{GELU}\!\left(\psi_h(h_t^c)\odot[\psi_s(h_j)+\psi_d(h_d)]\right)+b_o.\tag{6}
\]
Here, $\psi_h,\psi_s,\psi_d$ are the projections of the token, target, and global decision representations, respectively; $\odot$ denotes element-wise multiplication; and $W_o,b_o$ are the output-layer parameters. The global bias in \hyperlink{eq-2}{Eq. (2)} is constant across positions for a given target. In \hyperlink{eq-6}{Eq. (6)}, by contrast, the conditioning vector interacts multiplicatively with the token representation, so the effect of DECIDE on label logits can vary across positions. For each $(t,j)$, the model computes $p_{t,j}(a)=\operatorname{softmax}(\ell_{t,j})_a$ over the IO (two-class) or BIO (three-class) label space and selects the most probable label. Predictions for different targets may overlap.\par
Unifying the decision-layer matching parameters across granularities and allowing multiple targets at a single token are separate design choices. We compare the complete UniDecision and SepDecision architectures under non-competitive IO labeling. Within UniDecision, we additionally compare the two membership rules; within SepDecision, we compare IO and BIO labeling (\hyperlink{tbl-1}{Table 1}).\par
\begin{table}[!htbp]\centering\hypertarget{tbl-1}{}{\parskip=0pt\fontsize{9.5}{12}\selectfont \raggedright \textbf{Table 1. Evaluated decision configurations and their span representation capabilities.}\par}\vskip3pt
{\fontsize{9}{10.2}\selectfont \setlength{\tabcolsep}{3pt}\renewcommand{\arraystretch}{1.08}\parskip=0pt
\noindent\begin{tabular*}{\linewidth}{@{}l@{\extracolsep{\fill}}ccccc@{}}\toprule[.75pt]
\textbf{Configuration}&\shortstack{\textbf{Head}\\\textbf{organization}}&\textbf{Extraction}&\shortstack{\textbf{Cross-target}\\\textbf{overlap}}&\shortstack{\textbf{Same-target}\\\textbf{adjacent}}&\shortstack{\textbf{Same-target}\\\textbf{overlap}}\\\midrule[.4pt]
UniDecision-comp & Unified & Competitive & No & No & No\\
UniDecision & Unified & Non-comp. (IO) & Yes & No & No\\
SepDecision (BIO) & Task-specific & Non-comp. (BIO) & Yes & Yes & No\\
SepDecision & Task-specific & Non-comp. (IO) & Yes & No & No\\
\bottomrule[.75pt]\end{tabular*}\par}
\vskip3pt{\parskip=0pt\fontsize{9.5}{12}\selectfont \raggedright All four configurations are trained separately. Unified denotes a common pair of Q/K projections across granularities, and Task-specific denotes separate decision heads. The final three columns indicate whether the configuration can represent cross-target overlap, adjacent spans within a target, and overlapping spans within a target, respectively.\par}
\end{table}
\pdfbookmark[2]{Multi-granularity Joint Learning}{bm-sub-96}
\subsubsection*{Multi-granularity Joint Learning}
Let $\mathcal L_{\mathrm{seq}}$ and $\mathcal L_{\mathrm{ext}}$ denote the sequence-level and extraction supervision losses, respectively, with corresponding weights $\lambda_{\mathrm{seq}}$ and $\lambda_{\mathrm{ext}}$. The joint training objective is
\[\hypertarget{eq-7}{}
\mathcal L_{\mathrm{joint}}=\lambda_{\mathrm{seq}}\mathcal L_{\mathrm{seq}}+\lambda_{\mathrm{ext}}\mathcal L_{\mathrm{ext}}.\tag{7}
\]
The sequence-level loss supervises candidate decisions. Competitive extraction applies cross-entropy across all targets and the null class at each token. Non-competitive extraction uses target–token pairs as prediction units. UniDecision applies binary cross-entropy to membership probabilities, whereas SepDecision applies categorical cross-entropy to its IO or BIO labels. Some configurations also incorporate target-presence and ranking losses (\hyperlink{sec-a-4}{Appendix A.4}). Let $\theta_s,\theta_t$ denote the parameters of SepDecision's sequence- and token-level heads, respectively. The decision-layer gradients for the two architectures are
\[\hypertarget{eq-8}{}
\begin{aligned}
\nabla_{\theta_u}\mathcal L_{\mathrm{joint}}&=\lambda_{\mathrm{seq}}\nabla_{\theta_u}\mathcal L_{\mathrm{seq}}+\lambda_{\mathrm{ext}}\nabla_{\theta_u}\mathcal L_{\mathrm{ext}},\\
\nabla_{\theta_s}\mathcal L_{\mathrm{joint}}&=\lambda_{\mathrm{seq}}\nabla_{\theta_s}\mathcal L_{\mathrm{seq}},\\
\nabla_{\theta_t}\mathcal L_{\mathrm{joint}}&=\lambda_{\mathrm{ext}}\nabla_{\theta_t}\mathcal L_{\mathrm{ext}}.
\end{aligned}\tag{8}
\]
In \hyperlink{eq-8}{Eq. (8)}, the first line corresponds to UniDecision and the remaining two to SepDecision. Both sets of supervision update the trainable backbone in either architecture. UniDecision additionally extends joint optimization to the matching parameters at the decision layer (\hyperlink{fig-5}{Figure 5}). The additional projection $\phi_d$ in the competitive instance receives only extraction supervision. The gradient directions induced by the two losses on the unified parameters need not agree.\par
Because the architectures use different extraction heads, they may differ even when trained solely on extraction. For each architecture, we independently perform extraction-only SFT and joint SFT from the same initial model. We then compare the difference in extraction Macro-F1 between UniDecision and SepDecision across the two training conditions.\par
\begin{figure}[!htbp]\centering\hypertarget{fig-5}{}\includegraphics[width=1.0\linewidth,height=0.79\textheight,keepaspectratio]{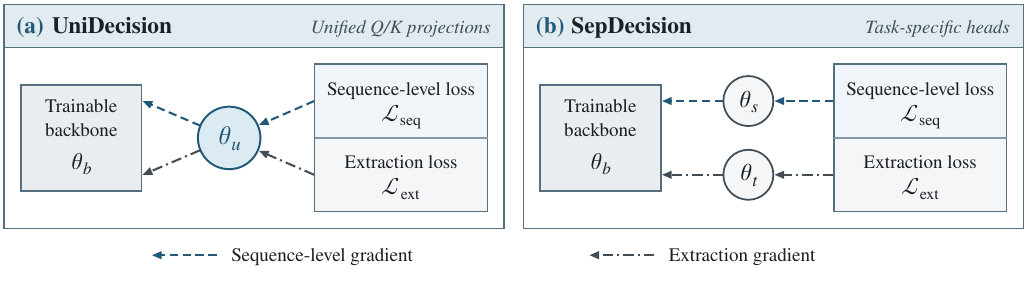}\par\vskip4pt
{\parskip=0pt\fontsize{9.5}{12}\selectfont \raggedright \textbf{Figure 5.} Scope of supervision under non-competitive IO labeling. Blue dashed lines and dark-gray dash-dotted lines trace the backward paths of the sequence-level and extraction losses, respectively; circles represent decision-head parameters. Both losses update the trainable backbone parameters. At the decision layer, the matching parameters of UniDecision receive both sources of supervision, whereas the two heads of SepDecision are optimized separately by the corresponding tasks.\par}\end{figure}
\pdfbookmark[1]{3.4 Structured Decision Post-Training}{bm-sec-3-4}
\subsection*{\hypertarget{sec-3-4}{}3.4 Structured Decision Post-Training}
Extraction supervision during joint SFT primarily acts on local labels, whereas strict span matching requires both the target type and both span boundaries to be correct. A single misclassified boundary token may invalidate an entire span. To make local predictions more responsive to overall extraction quality, SDPT begins with the jointly trained model, optimizes decisions against a reward defined over complete extraction predictions, and then uses a teacher's label distributions to refine selected membership decisions.\par
\pdfbookmark[2]{Local Decisions and Sampled Label Assignments}{bm-sub-107}
\subsubsection*{Local Decisions and Sampled Label Assignments}
For an extraction example $x$, let $\mathcal U(x)$ denote its set of valid prediction units. An action is the selection of a label at one such unit. In the competitive design, a unit is a token $u=t$, with action space $\mathcal A_u=\{0,\ldots,K\}$. In the non-competitive design, a unit is a target–token pair $u=(j,t)$, with action space $\{\mathrm I,\mathrm O\}$ or $\{\mathrm B,\mathrm I,\mathrm O\}$. A single forward pass produces the local distributions $p_\theta(a\mid x,u)$. In \hyperlink{eq-4}{Eq. (4)}, the membership probability is the probability of label I. A complete prediction is denoted by $A=(a_u)_{u\in\mathcal U(x)}$ and is decoded under the corresponding output rule into the span set $Y=\operatorname{Decode}(A)$.\par
\pdfbookmark[2]{Reward-guided Decision Optimization}{bm-sub-109}
\subsubsection*{Reward-guided Decision Optimization}
The first stage draws on the group-relative advantage estimation of Group Relative Policy Optimization (GRPO; \hyperlink{ref-42}{Shao et al., 2024}). For a given input, we sample $G$ complete label assignments $A_g=(a_{g,u})_{u\in\mathcal U(x)}$ from the local distributions obtained in one forward pass and decode them into $Y_g$, respectively. The reward for each assignment is
\[\hypertarget{eq-9}{}
R_g=0.75F_{\mathrm{extract}}(Y_g,Y^*)+0.25F_{\mathrm{presence}}(Y_g,Y^*).\tag{9}
\]
For six configurations, $F_{\mathrm{extract}}$ uses strict span F1; for the other two, it uses per-target token-coverage F1. The target-presence term $F_{\mathrm{presence}}$ is the F1 score between the sets of targets present in the predicted and reference spans (\hyperlink{sec-b}{Appendix B}). We normalize the $G$ rewards for each input within their group and clip the resulting advantages. The advantage $\widehat A_g$ of each prediction weights the log probabilities of all valid sampled actions within that prediction, giving the following optimization objective:
\[\hypertarget{eq-10}{}
\begin{aligned}
\ell^{\mathrm R}_{g,u}&=-\operatorname{sg}(\widehat A_g)\log p_\theta(a_{g,u}\mid x,u),\\
\mathcal L_{\mathrm{PG}}&=\operatorname{Reduce}_{x,g,u}\,[\ell^{\mathrm R}_{g,u}],\\
\mathcal L_{\mathrm R}&=\mathcal L_{\mathrm{PG}}+\beta\mathcal L_{\mathrm{ref}}-\eta_H\overline H+\lambda_{\mathrm{HR}}\mathcal L_{\mathrm{HR}}+\mathcal L_{\mathrm{floor}}.
\end{aligned}\tag{10}
\]
Here, $\operatorname{sg}$ denotes the stop-gradient operator, and $\operatorname{Reduce}$ aggregates valid-unit losses across samples in the batch. Positive advantages increase the probability of sampled actions, while negative advantages decrease it. The reference term $\mathcal L_{\mathrm{ref}}$ constrains deviations of the local distributions from reference distributions produced by the frozen SFT decision head applied to the current backbone representations. The terms $\overline H$, $\mathcal L_{\mathrm{HR}}$, and $\mathcal L_{\mathrm{floor}}$ correspond to policy entropy, auxiliary supervision on high-reward predictions, and an entropy-floor constraint, respectively; their use is configuration-dependent (\hyperlink{sec-b}{Appendix B}).\par
\pdfbookmark[2]{Teacher-guided Decision Distillation}{bm-sub-115}
\subsubsection*{Teacher-guided Decision Distillation}
All actions within a complete prediction inherit the same relative advantage. This outcome-level signal provides limited guidance about the preferred label at an individual position. Inspired by Multi-Teacher On-Policy Distillation (MOPD; \hyperlink{ref-29}{Ma et al., 2026}), we use a single teacher in the second stage and select distillation units based on the student's current predictions. The student is initialized from the model selected in the first stage according to extraction performance, and the frozen 27B SFT model serves as the teacher.\par
Selecting the student's highest-probability label at each unit produces the greedy prediction $A^*$. We apply constrained random label substitutions to obtain $\widetilde A_g=\operatorname{Edit}(A^*)$. Let $m_u^T=1$ indicate that the teacher distribution can be aligned. The set of units selected by the $g$-th edit is
\[\hypertarget{eq-11}{}
\begin{aligned}
a_u^*&=\arg\max_{a\in\mathcal A_u}p_\theta(a\mid x,u),\\
\mathcal E_g(x)&=\{u\in\mathcal U(x):\widetilde a_{g,u}\ne a_u^*,\ m_u^T=1\}.
\end{aligned}\tag{11}
\]
Label substitutions determine only the distillation positions; the substituted labels themselves are not used as supervision. The teacher and student both process the original input. Extraction targets are aligned according to their semantic definitions, and tokens are aligned according to source character intervals. Let $\widetilde p_T(\cdot\mid x,u)$ denote the teacher distribution mapped into the student's label space. We compute forward KL divergence from the teacher to the student at the selected units:
\[\hypertarget{eq-12}{}
\ell^{\mathrm D}_u(x)=\sum_{a\in\mathcal A_u}\widetilde p_T(a\mid x,u)\log\frac{\widetilde p_T(a\mid x,u)}{p_\theta(a\mid x,u)}.\tag{12}
\]
Let $\mathcal B$ be the set of inputs in a batch and $\mathcal G(x)$ denote the set of edit indices for example $x$. The second-stage optimization objective is
\[\hypertarget{eq-13}{}
\mathcal L_{\mathrm D}=\lambda_{\mathrm{gold}}\mathcal L_{\mathrm{gold}}
+\sum_{x\in\mathcal B}\sum_{g\in\mathcal G(x)}\sum_{u\in\mathcal E_g(x)}
w^{\mathrm D}_{x,g,u}\,\ell^{\mathrm D}_u(x)+\mathcal R_{\mathrm D}.\tag{13}
\]
The weight $w^{\mathrm D}_{x,g,u}$ incorporates the distillation and reduction weights. If a unit is selected multiple times, the weights of its corresponding terms in \hyperlink{eq-13}{Eq. (13)} can be combined (\hyperlink{sec-c}{Appendix C}). The term $\mathcal R_{\mathrm D}$ is an optional reference constraint. Gradients do not propagate through discrete unit selection. All original supervised units retain their ground-truth label losses. Both stages train only on extraction data, select checkpoints according to extraction performance, and leave the inference and decoding rules unchanged. In both architectures, extraction supervision can affect single-choice predictions through the trainable backbone parameters; UniDecision additionally provides a pathway through the unified projections. \hyperlink{sec-4-4}{Section 4.4} examines extraction and single-choice performance in this setting.\par
\FloatBarrier
\pdfbookmark[0]{4 Experiments}{bm-sec-4}
\section*{\hypertarget{sec-4}{}4 Experiments}
Our evaluation addresses three questions. First, how effectively can token-level decisions recover source spans? Second, how does the relative performance of the two decision architectures change between extraction-only and joint training? Third, how does extraction-focused post-training affect both source localization and single-choice prediction?\par
\pdfbookmark[1]{4.1 Experimental Setup}{bm-sec-4-1}
\subsection*{\hypertarget{sec-4-1}{}4.1 Experimental Setup}
\textbf{Training Data and Augmentation.} The joint SFT corpus contains 757,195 examples: 400,478 for information extraction and 356,717 for the three sequence-level tasks (Choice, Noul, and Score; \hyperlink{tbl-a1}{Table A1}). The extraction data cover Chinese and English spoken-language understanding, financial information extraction, and event argument extraction. To reduce dependence on option or target order, we permute extraction targets or single-choice candidates in eligible examples and update the annotations accordingly.\par
We additionally construct single-target examples from multi-target examples, generating positive and negative instances according to whether annotated spans exist for the selected target. This augmentation contributes 87,314 additional examples. In the resulting extraction corpus, 17.84\% of examples have no matching spans for any specified target; such examples teach the model when to return an empty set. Data augmentation and input representations are detailed in \hyperlink{sec-a-2}{Appendices A.2}–\hyperlink{sec-a-3}{A.3}.\par
\textbf{Backbones and Training Configurations.} We train each of the four configurations in \hyperlink{tbl-1}{Table 1} on Qwen3.5-4B, Qwen3.5-9B, Qwen3.5-27B (\hyperlink{ref-38}{Qwen Team, 2026}), and Ling-3.0-Tiny (\hyperlink{ref-19}{inclusionAI, 2026}). All backbones first undergo sequence-level decision intermediate training. For each backbone and configuration, extraction-only SFT and joint SFT are independently initialized from the same decision model; the former uses extraction data alone, while the latter uses the data for all four task types. On the 4B backbone, for example, SFT updates only the LoRA parameters (\hyperlink{ref-18}{Hu et al., 2022}) and decision heads (\hyperlink{sec-a-4}{Appendix A.4}).\par
SFT checkpoints are selected based on their performance on the reported evaluation sets. SDPT starts from the joint SFT models, applying reinforcement learning (RL) with rewards based on extraction quality and target-presence accuracy (\hyperlink{sec-b}{Appendix B}). The selected RL checkpoint then initializes the student for distillation from the frozen 27B SFT teacher. At both post-training stages, only extraction data are used for training, and checkpoint selection is based on extraction performance. The extraction evaluation sets serve both for model selection and for score reporting; single-choice scores are not used for checkpoint selection in either post-training stage.\par
\textbf{Benchmarks and Metrics.} We evaluate information extraction on ten benchmarks spanning Chinese and English dialogue understanding, financial information extraction, and event argument extraction. A prediction counts as correct only when the target type and both source character boundaries match the annotation exactly. Macro-F1 is the equally weighted mean of the ten strict span F1 scores. Micro-F1 is computed by pooling true positives, false positives, and false negatives across the benchmarks before calculating F1.\par
Choice, Noul, and Score all participate in joint SFT; the sequence-level evaluation reported in this work focuses on single-choice prediction. At inference, the model selects the highest-scoring candidate. We compute accuracy separately for each of twelve single-choice benchmarks and take their equally weighted mean as the overall accuracy (Acc.). Each evaluation uses all examples in the corresponding evaluation set. Scores are expressed on a percentage scale, and differences are reported in percentage points (pp). The evaluation sets and partition aggregation rules are detailed in \hyperlink{sec-d-1}{Appendix D.1}.\par
\textbf{Baselines.} Our extraction baselines include generative Qwen3.5 models at 4B, 9B, and 27B, ScaleDown Extract (\hyperlink{ref-41}{ScaleDown, 2026}), Clairic (\hyperlink{ref-07}{Cloudflare, 2026a}, \hyperlink{ref-08}{2026b}), the Liquid d1.2 family (\hyperlink{ref-25}{Liquid AI, 2026}), and PPLX Decider v1.3 (\hyperlink{ref-35}{Perplexity, 2026}). For single-choice prediction, we compare against candidate decision models including Jev and Kev. We evaluate all external baselines ourselves, using the same evaluation sets for models performing the same task. \hyperlink{tbl-d1-a}{Tables D1(a)}–\hyperlink{tbl-d1-b}{(b)} report the model comparisons under the respective task-adaptation settings.\par
\pdfbookmark[1]{4.2 Direct Decision Capability Expansion}{bm-sec-4-2}
\subsection*{\hypertarget{sec-4-2}{}4.2 Direct Decision Capability Expansion}
\pdfbookmark[2]{Information Extraction Performance}{bm-sub-135}
\subsubsection*{Information Extraction Performance}
\begin{figure}[!htbp]\centering\hypertarget{fig-6}{}\includegraphics[width=1\linewidth,height=0.79\textheight,keepaspectratio]{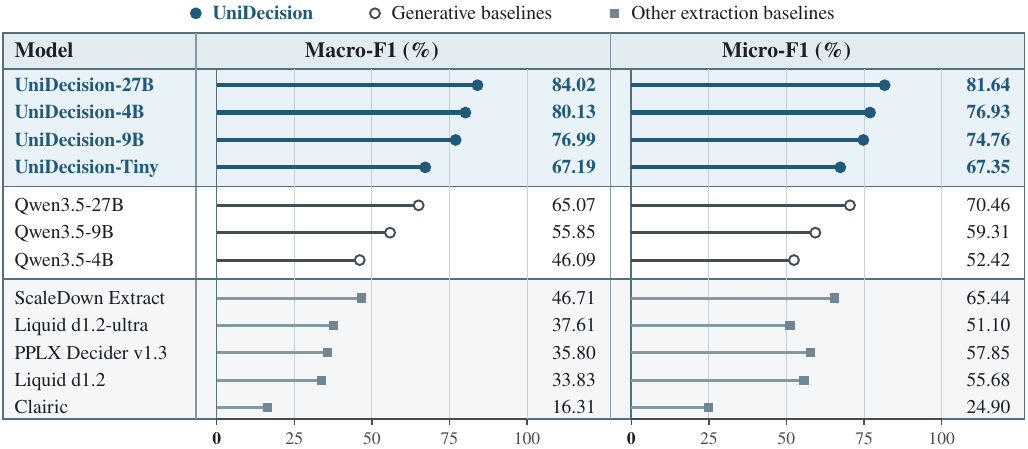}\par\vskip4pt
{\parskip=0pt\fontsize{9.5}{12}\selectfont \raggedright \textbf{Figure 6.} Information extraction performance (\%) of non-competitive UniDecision after joint SFT and external baselines. Both panels use the same model order; models are sorted by descending Macro-F1 within each group. Aggregate results are given in \hyperlink{tbl-d1-a}{Table D1(a)}.\par}\end{figure}
To assess the ability of token-level decisions to recover source spans, we compare the jointly trained non-competitive UniDecision models against generative Qwen3.5 models of corresponding sizes. As shown in \hyperlink{fig-6}{Figure 6}, UniDecision exceeds the respective generative baselines on both Macro-F1 and Micro-F1 at all three model sizes (4B, 9B, and 27B).\par
The advantage is also apparent across model sizes. The 4B UniDecision achieves 80.13 Macro-F1 and 76.93 Micro-F1, exceeding the 27B generative baseline by 15.06 and 6.47~pp, respectively. The 27B UniDecision obtains the highest scores on both metrics among the models shown in \hyperlink{fig-6}{Figure 6}, reaching 84.02 Macro-F1 and 81.64 Micro-F1.\par
\pdfbookmark[2]{Competitive vs. Non-competitive Decision}{bm-sub-140}
\subsubsection*{Competitive vs. Non-competitive Decision}
UniDecision-comp and UniDecision in \hyperlink{tbl-2}{Table 2} implement the competitive and non-competitive decision heads, respectively. The competitive configuration achieves higher Macro-F1 on all four backbones, with an average advantage of 4.67~pp. It also obtains higher Micro-F1 on the 4B, 9B, and Tiny backbones, but trails the non-competitive configuration by 1.35~pp on 27B.\par
These numerical comparisons should be considered alongside the span representation constraints of the two designs. When spans associated with different targets overlap in the source, the membership rules differ in what they can express. In the Paris example from \hyperlink{fig-1}{Figure 1}, the competitive head can assign the token to Destination or City, but not both; the non-competitive head can preserve both annotations (\hyperlink{tbl-1}{Table 1}). To ensure that both architectures support cross-target overlap and use the same span labeling scheme, the \hyperlink{sec-4-3}{next section} compares non-competitive IO configurations of UniDecision and SepDecision.\par
\pdfbookmark[1]{4.3 Unified Decision Framework and Multi-granularity Joint Learning}{bm-sec-4-3}
\subsection*{\hypertarget{sec-4-3}{}4.3 Unified Decision Framework and Multi-granularity Joint Learning}
\pdfbookmark[2]{Multi-granularity Decision Performance}{bm-sub-144}
\subsubsection*{Multi-granularity Decision Performance}
\begin{figure}[!htbp]\centering\hypertarget{fig-7}{}\includegraphics[width=1\linewidth,height=0.79\textheight,keepaspectratio]{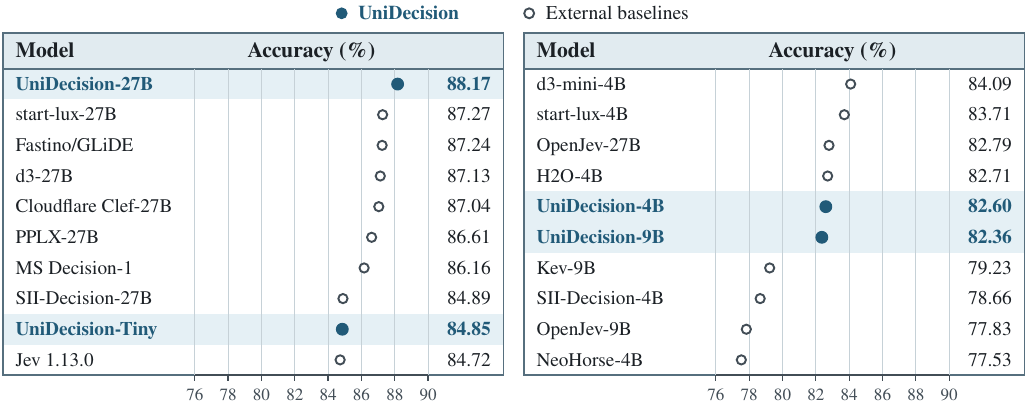}\par\vskip4pt
{\parskip=0pt\fontsize{9.5}{12}\selectfont \raggedright \textbf{Figure 7.} Equally weighted mean accuracy (\%) across twelve single-choice evaluations for non-competitive UniDecision after joint SFT and external baselines. Models are sorted by descending accuracy, reading down the left column and then the right. Filled markers denote UniDecision and hollow markers denote external models. Mean scores are listed in \hyperlink{tbl-d1-b}{Table D1(b)}. Per-benchmark results for our models are provided in \hyperlink{tbl-d2-b}{Tables D2(b)}, \hyperlink{tbl-d8}{D8}, and \hyperlink{tbl-d10}{D10}; those for external baselines are reported in \hyperlink{tbl-d3-a}{Tables D3(a)}–\hyperlink{tbl-d3-b}{(b)}.\par}\end{figure}
We next assess source localization and candidate judgment within the same jointly trained models (\hyperlink{fig-7}{Figure 7}; \hyperlink{tbl-2}{Table 2}). The 27B UniDecision achieves 84.02 extraction Macro-F1 and 88.17\% mean single-choice accuracy, surpassing start-lux-27b, the strongest evaluated external single-choice baseline, by 0.90~pp. The 9B UniDecision achieves an extraction Macro-F1 of 76.99 and a mean single-choice accuracy of 82.36\%, exceeding Kev-9B by 3.13~pp on the latter.\par
The relative ranking of backbones is not identical across the two granularities. For instance, Tiny UniDecision achieves higher mean single-choice accuracy than its 4B and 9B counterparts, despite lower extraction Macro-F1 than either of them.\par
\pdfbookmark[2]{Architecture Ranking under Extraction-only and Joint Training}{bm-sub-149}
\subsubsection*{Architecture Ranking under Extraction-only and Joint Training}
\begin{table}[!htbp]\centering\hypertarget{tbl-2}{}{\parskip=0pt\fontsize{9.5}{12}\selectfont \raggedright \textbf{Table 2. Joint SFT performance (\%) of the four decision configurations across model backbones.} Bold values indicate the best result for each metric within a backbone.\par}\vskip3pt
{\par\begingroup\centering\fontsize{9.5}{14.35}\selectfont\setlength{\tabcolsep}{2.3pt}\renewcommand{\arraystretch}{1.0}\setlength{\aboverulesep}{2.1pt}\setlength{\belowrulesep}{2.1pt}\parskip=0pt\begin{adjustbox}{max width=\linewidth}\begin{tabular*}{1\linewidth}{@{\extracolsep{\fill}}llccc@{}}\toprule[.75pt]\multicolumn{2}{c}{\bfseries } & \multicolumn{2}{c}{\bfseries Information Extraction} & \multicolumn{1}{c}{\bfseries Choice}\\\cmidrule(lr){3-4}\cmidrule(lr){5-5}
{\bfseries Backbone} & {\bfseries Configuration} & {\bfseries Macro-F1} & {\bfseries Micro-F1} & {\bfseries Acc.}\\\midrule[.45pt]
Qwen3.5-4B & UniDecision-comp & \textbf{82.94} & \textbf{77.43} & 82.44\\
 & UniDecision & 80.13 & 76.93 & \textbf{82.60}\\
 & SepDecision (BIO) & 77.39 & 74.76 & 82.59\\
 & SepDecision & 77.57 & 74.98 & 82.52\\
\midrule[.3pt]Qwen3.5-9B & UniDecision-comp & \textbf{83.55} & \textbf{79.02} & 82.38\\
 & UniDecision & 76.99 & 74.76 & 82.36\\
 & SepDecision (BIO) & 69.56 & 68.89 & \textbf{83.20}\\
 & SepDecision & 68.61 & 68.93 & 82.94\\
\midrule[.3pt]Qwen3.5-27B & UniDecision-comp & \textbf{85.20} & 80.29 & 87.94\\
 & UniDecision & 84.02 & \textbf{81.64} & 88.17\\
 & SepDecision (BIO) & 82.35 & 79.15 & \textbf{88.29}\\
 & SepDecision & 82.10 & 78.52 & 88.19\\
\midrule[.3pt]Ling-3.0-Tiny & UniDecision-comp & \textbf{75.33} & \textbf{73.10} & 84.82\\
 & UniDecision & 67.19 & 67.35 & 84.85\\
 & SepDecision (BIO) & 63.38 & 66.86 & 84.95\\
 & SepDecision & 66.97 & 68.70 & \textbf{85.31}\\
\bottomrule[.7pt]\end{tabular*}\end{adjustbox}\par\endgroup}
\vskip3pt{\parskip=0pt\fontsize{9.5}{12}\selectfont \raggedright Even with the same backbone, a comparison restricted to jointly trained models cannot establish whether the relative extraction performance of the two architectures was already present under extraction-only training. We therefore compute the difference in Macro-F1 between UniDecision and SepDecision under each training condition, using non-competitive IO for both. Each architecture retains its own input encoding, matching function, and supervision objective (\hyperlink{sec-3-3}{Section 3.3}).\par}
\end{table}
\begin{figure}[!htbp]\centering\hypertarget{fig-8}{}\includegraphics[width=1\linewidth,height=0.79\textheight,keepaspectratio]{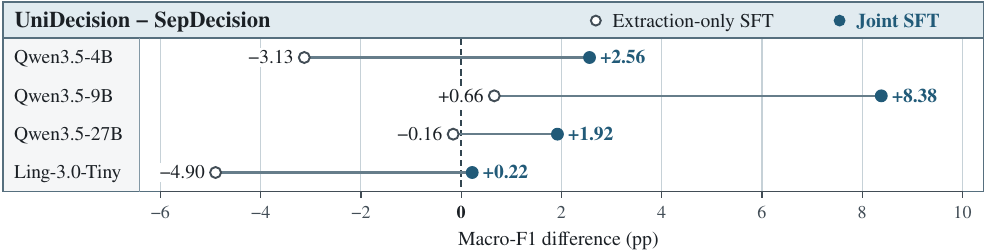}\par\vskip4pt
{\parskip=0pt\fontsize{9.5}{12}\selectfont \raggedright \textbf{Figure 8.} Difference in extraction Macro-F1 (UniDecision minus SepDecision, in pp) under non-competitive IO labeling. Positive values favor UniDecision. Hollow and filled markers indicate differences under extraction-only SFT and joint SFT, respectively. For a given backbone and configuration, both training conditions begin from the same initial decision model.\par}\end{figure}
Under extraction-only SFT, SepDecision achieves higher Macro-F1 on 4B, 27B, and Tiny. Joint SFT reverses the ranking on all three backbones and increases UniDecision's advantage on 9B from 0.66 to 8.38~pp. UniDecision consequently leads on all four backbones under joint training (\hyperlink{fig-8}{Figure 8}).\par
Averaged equally across the four backbones, the difference in extraction Macro-F1 between UniDecision and SepDecision changes from \ensuremath{-}1.88~pp under extraction-only SFT to +3.27~pp under joint SFT, a shift of 5.15~pp (\hyperlink{tbl-d5}{Table D5}). Relative to their own extraction-only counterparts, the respective average changes for UniDecision and SepDecision are \ensuremath{-}2.44 and \ensuremath{-}7.59~pp. On the 4B backbone, joint UniDecision exceeds its extraction-only model by 0.82~pp, whereas SepDecision falls 4.87~pp below its counterpart. On the remaining three backbones, both architectures obtain lower scores than their corresponding extraction-only models, but the reductions are smaller for UniDecision. Under joint SFT, UniDecision also achieves an average Micro-F1 advantage of 2.39~pp over SepDecision, alongside a 0.25~pp lower mean single-choice accuracy (\hyperlink{tbl-2}{Table 2}).\par
\pdfbookmark[1]{4.4 Structured Decision Post-Training}{bm-sec-4-4}
\subsection*{\hypertarget{sec-4-4}{}4.4 Structured Decision Post-Training}
\pdfbookmark[2]{Extraction-focused Capability Enhancement}{bm-sub-158}
\subsubsection*{Extraction-focused Capability Enhancement}
The architectural comparison suggests that even the relatively stronger joint models have room for further improvement in extraction. For example, on Tiny, UniDecision leads SepDecision by 0.22~pp in Macro-F1 after joint SFT, but remains 6.15~pp below its own extraction-only model (\hyperlink{tbl-d5}{Table D5}). We therefore investigate how to strengthen extraction while preserving single-choice capability.\par
We apply SDPT to all four jointly trained configurations on the 4B and Tiny backbones. Before post-training, seven of these eight configurations have lower extraction Macro-F1 than their respective extraction-only counterparts. After SDPT, all eight configurations improve over joint SFT on both Macro-F1 and Micro-F1, with average gains of 3.24 and 3.01~pp, respectively. Across the 80 comparisons formed by the eight configurations and ten extraction benchmarks, strict span F1 improves in every case (\hyperlink{fig-d3}{Figure D3}).\par
\pdfbookmark[2]{Comparison with Extraction-only SFT}{bm-sub-161}
\subsubsection*{Comparison with Extraction-only SFT}
Averaged across the eight configurations, the gap in extraction Macro-F1 relative to the extraction-only models narrows from \ensuremath{-}4.09~pp after joint SFT to \ensuremath{-}0.85~pp after the full SDPT procedure (\hyperlink{tbl-3}{Table 3}). The 4B UniDecision already leads its extraction-only counterpart by 0.82~pp after joint SFT; 4B SepDecision (BIO) and Tiny UniDecision-comp overtake their extraction-only counterparts after RL. By the end of distillation, these three configurations exceed their extraction-only models by 3.77, 1.42, and 1.86~pp, respectively. The other five configurations remain below their respective extraction-only results (\hyperlink{fig-d4}{Figure D4}).\par
\begin{table}[!htbp]\centering\hypertarget{tbl-3}{}{\parskip=0pt\fontsize{9.5}{12}\selectfont \raggedright \textbf{Table 3. Extraction performance and changes in single-choice accuracy under extraction-only SFT, joint SFT, and full SDPT.} The first three numerical columns report extraction Macro-F1 (\%), with the highest value in each row in bold. The final two columns show changes in extraction Micro-F1 and mean single-choice accuracy (pp) after full SDPT relative to joint SFT.\par}\vskip3pt
{\par\begingroup\centering\fontsize{9.4}{15}\selectfont\setlength{\tabcolsep}{2.3pt}\renewcommand{\arraystretch}{1.0}\setlength{\aboverulesep}{2.1pt}\setlength{\belowrulesep}{2.1pt}\parskip=0pt\begin{adjustbox}{max width=\linewidth}\begin{tabular*}{1\linewidth}{@{\extracolsep{\fill}}llccccc@{}}\toprule[.75pt]\multicolumn{2}{c}{\bfseries } & \multicolumn{3}{c}{\bfseries Extraction Macro-F1 (\%)} & \multicolumn{2}{c}{\bfseries SDPT \ensuremath{-} Joint (pp)}\\\cmidrule(lr){3-5}\cmidrule(lr){6-7}
{\bfseries Backbone} & {\bfseries Configuration} & {\bfseries Extract-only} & {\bfseries Joint} & {\bfseries SDPT} & {\bfseries \ensuremath{\Delta} Micro-F1} & {\bfseries \ensuremath{\Delta} Choice Acc.}\\\midrule[.45pt]
Qwen3.5-4B & UniDecision-comp & \textbf{84.32} & 82.94 & 83.52 & +2.12 & +0.67\\
 & UniDecision & 79.31 & 80.13 & \textbf{83.08} & +4.24 & +0.29\\
 & SepDecision (BIO) & 78.96 & 77.39 & \textbf{80.38} & +3.50 & +0.84\\
 & SepDecision & \textbf{82.44} & 77.57 & 80.14 & +3.44 & +0.88\\
\midrule[.3pt]Ling-3.0-Tiny & UniDecision-comp & 77.39 & 75.33 & \textbf{79.25} & +4.05 & +0.20\\
 & UniDecision & \textbf{73.34} & 67.19 & 71.06 & +2.96 & +0.61\\
 & SepDecision (BIO) & \textbf{69.62} & 63.38 & 68.50 & +2.18 & +0.25\\
 & SepDecision & \textbf{78.24} & 66.97 & 70.91 & +1.58 & +0.81\\
\bottomrule[.7pt]\end{tabular*}\end{adjustbox}\par\endgroup}
\vskip3pt{\parskip=0pt\fontsize{9.5}{12}\selectfont \raggedright Extract-only and Joint are independently trained from the same initial decision model. SDPT builds on Joint with sequential RL and teacher-guided distillation. Stage-wise scores are reported in \hyperlink{tbl-d6-a}{Tables D6(a)}–\hyperlink{tbl-d6-b}{(b)}.\par}
\end{table}
\pdfbookmark[2]{Stage-wise Analysis}{bm-sub-166}
\subsubsection*{Stage-wise Analysis}
\begin{figure}[!htbp]\centering\hypertarget{fig-9}{}\includegraphics[width=1\linewidth,height=0.79\textheight,keepaspectratio]{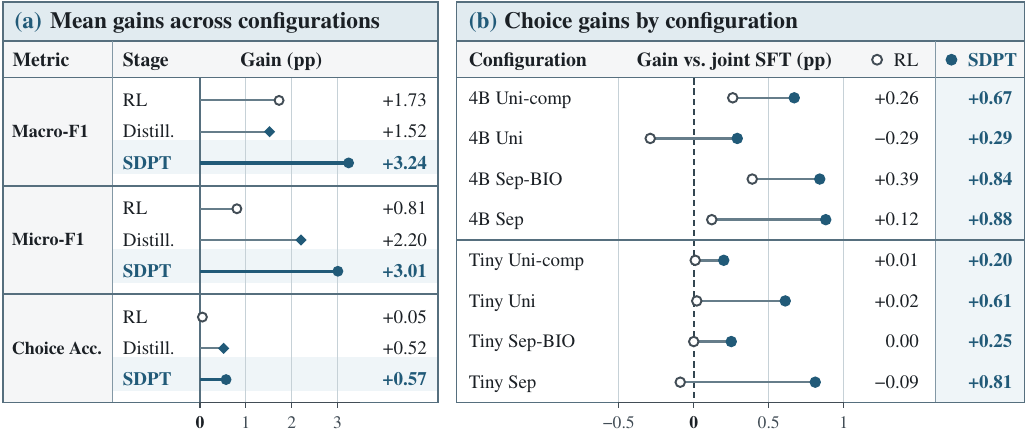}\par\vskip4pt
{\parskip=0pt\fontsize{9.5}{12}\selectfont \raggedright \textbf{Figure 9.} Stage-wise gains from extraction-focused post-training and changes in single-choice accuracy for individual configurations (pp). Left: average gains over eight configurations. RL and full SDPT are measured relative to joint SFT, while the distillation stage (Distill.) is measured relative to RL. Right: both endpoints are measured relative to joint SFT; the change from the hollow to the filled marker represents the single-choice gain during distillation.\par}\end{figure}
Both extraction metrics improve in all eight configurations at each post-training stage. Relative to joint SFT, RL increases average Macro-F1 and Micro-F1 by 1.73 and 0.81~pp, respectively. Subsequent distillation yields additional gains of 1.52 and 2.20~pp over the RL models (\hyperlink{fig-9}{Figure 9}). Under the training order studied here, the average Macro-F1 improvement is slightly greater during reward optimization, while the average Micro-F1 improvement is greater during the subsequent distillation stage.\par
\pdfbookmark[2]{Transfer from Extraction to Single-choice Prediction}{bm-sub-170}
\subsubsection*{Transfer from Extraction to Single-choice Prediction}
Both post-training stages use only extraction data and select models based on extraction performance. Nevertheless, after full SDPT, every configuration exceeds its joint SFT baseline in mean single-choice accuracy, with gains ranging from 0.20 to 0.88~pp and averaging 0.57~pp. According to the mean accuracies in \hyperlink{tbl-d6-b}{Table D6(b)}, five configurations improve after RL, one is unchanged, and two decline, for an average increase of 0.05~pp. All eight improve during subsequent distillation, with an average increase of 0.52~pp. Thus, under the training sequence examined in this work, most of the observed single-choice improvement emerges during the distillation stage.\par
Grouping the configurations by decision-head organization, the Unified and Task-specific groups obtain mean single-choice gains of 0.44 and 0.70~pp, respectively (\hyperlink{tbl-d11}{Table D11}). The presence of gains in both groups precludes attributing this transfer exclusively to the unified decision head.\par
The single-choice gains are not uniformly distributed across benchmarks. Of the 96 comparisons between eight configurations and twelve single-choice evaluations, 52 improve, 17 remain unchanged, and 27 decline. When we exclude each benchmark in turn and recompute the mean gain over the remaining eleven, seven configurations retain a positive gain in all twelve leave-one-out evaluations. The only exception is 4B UniDecision: removing BANKING77-3080 results in a mean change of \ensuremath{-}0.02~pp across the remaining eleven benchmarks (\hyperlink{tbl-d12}{Table D12}). Whereas extraction improves across all 80 comparisons, positive transfer to single-choice prediction is primarily reflected in the benchmark-averaged performance.\par
\FloatBarrier
\pdfbookmark[0]{5 Conclusion}{bm-sec-5}
\section*{\hypertarget{sec-5}{}5 Conclusion}
We introduce LingDT-Decision-Extract, extending direct decisions beyond explicit candidate selection to predicting target membership at source-token positions. Under dynamic schemas, the model can locate a variable number of source spans after a single backbone forward pass. The competitive head permits at most one target per position, whereas the non-competitive head allows multiple targets to be assigned to the same position.\par
UniDecision jointly learns a semantic matching function at the decision layer across sequence-level judgment and token-level localization. In the non-competitive IO comparison, the task-specific SepDecision architecture achieves higher extraction Macro-F1 on three of four backbones when supervised only on extraction. Introducing sequence-level supervision reverses the relative ordering on all three, and UniDecision leads on every backbone under joint training. The relative strengths of the architectures under multi-granularity learning therefore cannot be inferred from extraction-only performance alone.\par
SDPT optimizes decisions first according to the quality of complete extraction outputs and then uses local teacher label distributions to refine membership judgments. Across eight configurations on the 4B and Tiny backbones, SDPT improves both extraction Macro-F1 and Micro-F1. Averaged across the eight configurations, the Macro-F1 gap relative to extraction-only models narrows from 4.09 to 0.85~pp. Despite training and selecting models exclusively on extraction performance, all eight configurations also improve mean single-choice accuracy, with an average gain of 0.57~pp. Positive transfer from token-level extraction to sequence-level single-choice prediction is observed under both decision architectures, although the gains vary across benchmarks.\par
\FloatBarrier
\pdfbookmark[0]{References}{bm-sec-references}
\section*{\hypertarget{sec-references}{}References}
\begingroup\fontsize{9.6}{12.15}\selectfont\setlength{\parskip}{4.2pt}
{\hangindent=11pt\hangafter=1 \hypertarget{ref-01}{}Rishabh Agarwal, Nino Vieillard, Yongchao Zhou, Piotr Stanczyk, Sabela Ramos Garea, Matthieu Geist and Olivier Bachem. 2024. \href{https://proceedings.iclr.cc/paper_files/paper/2024/hash/5be69a584901a26c521c2b51e40a4c20-Abstract-Conference.html}{On-Policy Distillation of Language Models: Learning from Self-Generated Mistakes}. ICLR.\par}
{\hangindent=11pt\hangafter=1 \hypertarget{ref-02}{}Sahibzada Allahyar, Julia White, Dhruv Atreja, George Hurn-Maloney and Urchade Zaratiana. 2026. \href{https://arxiv.org/abs/2611.26509v2}{GLiDE: A Fast, Calibrated Decision Model Distilled from Reasoning Teachers}. arXiv preprint 2611.26509 (v2).\par}
{\hangindent=11pt\hangafter=1 \hypertarget{ref-03}{}Diogo Almeida. 2026. \href{https://typesafe.ai/blog/introducing-system-one-models-and-jev}{Introducing System One Models \& Jev}. TypeSafe AI Blog, September 15.\par}
{\hangindent=11pt\hangafter=1 \hypertarget{ref-04}{}Carlos André Antunes, Aldry Albuquerque, Gabriel de Melo Schmith, Natã Batista, Pedro Oziel Escobar da Silva, Stefano Benko Rossi, Lingrid Dietrich Lorenz da Silva, Flávia Cristina da Costa, Thiago Bertotto and Luis Fernando Fausto. 2026. \href{https://arxiv.org/abs/2610.25553}{Narrow Decision Models: A System-1 Architecture for Calibrated, Typed Decisions}. arXiv preprint 2610.25553.\par}
{\hangindent=11pt\hangafter=1 \hypertarget{ref-05}{}Iñigo Casanueva, Tadas Temčinas, Daniela Gerz, Matthew Henderson and Ivan Vulić. 2020. \href{https://aclanthology.org/2020.nlp4convai-1.5/}{Efficient Intent Detection with Dual Sentence Encoders}. 2nd Workshop on Natural Language Processing for Conversational AI, pages 38–45.\par}
{\hangindent=11pt\hangafter=1 \hypertarget{ref-06}{}J. Harry Caufield, Harshad Hegde, Vincent Emonet, Nomi L. Harris, Marcin P. Joachimiak, Nicolas Matentzoglu, HyeongSik Kim, Sierra Moxon, Justin T. Reese, Melissa A. Haendel, Peter N. Robinson and Christopher J. Mungall. 2024. \href{https://pubmed.ncbi.nlm.nih.gov/38383067/}{Structured Prompt Interrogation and Recursive Extraction of Semantics (SPIRES): A Method for Populating Knowledge Bases Using Zero-Shot Learning}. Bioinformatics, 40(3):btae104. \href{https://doi.org/10.1093/bioinformatics/btae104}{DOI}.\par}
{\hangindent=11pt\hangafter=1 \hypertarget{ref-07}{}Cloudflare. 2026a. \href{https://blog.cloudflare.com/clairic-extraction-model/}{Introducing Clairic, a New System One Class of Extraction Models}. Cloudflare Blog.\par}
{\hangindent=11pt\hangafter=1 \hypertarget{ref-08}{}Cloudflare. 2026b. \href{https://blog.cloudflare.com/open-clairic/}{An Updated Clairic and Clairic-flash Are Now Open-weight, from the New Workers AI Superintelligence Team}. Cloudflare Blog.\par}
{\hangindent=11pt\hangafter=1 \hypertarget{ref-09}{}Convai Innovations. 2026. \href{https://huggingface.co/convaiinnovations/laya}{Laya: Non-autoregressive System 1 Decision Engine}. GitHub repository and Hugging Face model card. \href{https://github.com/NandhaKishorM/laya}{Repository}.\par}
{\hangindent=11pt\hangafter=1 \hypertarget{ref-10}{}Alice Coucke, Alaa Saade, Adrien Ball, Théodore Bluche, Alexandre Caulier, David Leroy, Clément Doumouro, Thibault Gisselbrecht, Francesco Caltagirone, Thibaut Lavril, Maël Primet and Joseph Dureau. 2018. \href{https://arxiv.org/abs/1805.10190}{Snips Voice Platform: An Embedded Spoken Language Understanding System for Private-by-Design Voice Interfaces}. arXiv preprint 1805.10190.\par}
{\hangindent=11pt\hangafter=1 \hypertarget{ref-11}{}Jacob Devlin, Ming-Wei Chang, Kenton Lee and Kristina Toutanova. 2019. \href{https://aclanthology.org/N19-1423/}{BERT: Pre-training of Deep Bidirectional Transformers for Language Understanding}. NAACL-HLT, pages 4171–4186.\par}
{\hangindent=11pt\hangafter=1 \hypertarget{ref-12}{}Markus Eberts and Adrian Ulges. 2020. \href{https://journals.sagepub.com/doi/10.3233/FAIA200321}{Span-Based Joint Entity and Relation Extraction with Transformer Pre-Training}. ECAI.\par}
{\hangindent=11pt\hangafter=1 \hypertarget{ref-13}{}Fastino. 2026. \href{https://huggingface.co/fastino/GLiNER2.5-Decide}{GLiNER2.5-Decide}. Model card, GLiNER2 software repository, and release notes. \href{https://github.com/fastino-ai/GLiNER2}{Repository}; \href{https://github.com/fastino-ai/GLiNER2/releases}{release notes}.\par}
{\hangindent=11pt\hangafter=1 \hypertarget{ref-14}{}Jack FitzGerald, Christopher Hench, Charith Peris, Scott Mackie, Kay Rottmann, Ana Sanchez, Aaron Nash, Liam Urbach, Vishesh Kakarala, Richa Singh, Swetha Ranganath, Laurie Crist, Misha Britan, Wouter Leeuwis, Gokhan Tur and Prem Natarajan. 2023. \href{https://aclanthology.org/2023.acl-long.235/}{MASSIVE: A 1M-Example Multilingual Natural Language Understanding Dataset with 51 Typologically-Diverse Languages}. ACL, pages 4277–4302.\par}
{\hangindent=11pt\hangafter=1 \hypertarget{ref-15}{}Chih-Wen Goo, Guang Gao, Yun-Kai Hsu, Chih-Li Huo, Tsung-Chieh Chen, Keng-Wei Hsu and Yun-Nung Chen. 2018. \href{https://aclanthology.org/N18-2118/}{Slot-Gated Modeling for Joint Slot Filling and Intent Prediction}. NAACL-HLT, pages 753–757.\par}
{\hangindent=11pt\hangafter=1 \hypertarget{ref-16}{}Charles T. Hemphill, John J. Godfrey and George R. Doddington. 1990. \href{https://aclanthology.org/H90-1021/}{The ATIS Spoken Language Systems Pilot Corpus}. Speech and Natural Language Workshop.\par}
{\hangindent=11pt\hangafter=1 \hypertarget{ref-17}{}Geoffrey Hinton, Oriol Vinyals and Jeff Dean. 2015. \href{https://arxiv.org/abs/1503.02531}{Distilling the Knowledge in a Neural Network}. arXiv preprint 1503.02531.\par}
{\hangindent=11pt\hangafter=1 \hypertarget{ref-18}{}Edward J. Hu, Yelong Shen, Phillip Wallis, Zeyuan Allen-Zhu, Yuanzhi Li, Shean Wang, Lu Wang and Weizhu Chen. 2022. \href{https://www.microsoft.com/en-us/research/publication/lora-low-rank-adaptation-of-large-language-models/}{LoRA: Low-Rank Adaptation of Large Language Models}. ICLR.\par}
{\hangindent=11pt\hangafter=1 \hypertarget{ref-19}{}inclusionAI. 2026. \href{https://huggingface.co/inclusionAI/Ling-3.0-tiny}{Ling-3.0-tiny}. Model card, Hugging Face.\par}
{\hangindent=11pt\hangafter=1 \hypertarget{ref-20}{}Yizhu Jiao, Ming Zhong, Sha Li, Ruining Zhao, Siru Ouyang, Heng Ji and Jiawei Han. 2023. \href{https://aclanthology.org/2023.emnlp-main.620/}{Instruct and Extract: Instruction Tuning for On-Demand Information Extraction}. EMNLP, pages 10030–10051.\par}
{\hangindent=11pt\hangafter=1 \hypertarget{ref-21}{}John D. Lafferty, Andrew McCallum and Fernando C. N. Pereira. 2001. \href{https://repository.upenn.edu/bitstreams/4905e2c0-e9d5-4961-804b-973de8bdfc7c/download}{Conditional Random Fields: Probabilistic Models for Segmenting and Labeling Sequence Data}. ICML, pages 282–289.\par}
{\hangindent=11pt\hangafter=1 \hypertarget{ref-22}{}Guillaume Lample, Miguel Ballesteros, Sandeep Subramanian, Kazuya Kawakami and Chris Dyer. 2016. \href{https://aclanthology.org/N16-1030/}{Neural Architectures for Named Entity Recognition}. NAACL-HLT, pages 260–270.\par}
{\hangindent=11pt\hangafter=1 \hypertarget{ref-23}{}Xiaoya Li, Jingrong Feng, Yuxian Meng, Qinghong Han, Fei Wu and Jiwei Li. 2020a. \href{https://aclanthology.org/2020.acl-main.519/}{A Unified MRC Framework for Named Entity Recognition}. ACL, pages 5849–5859.\par}
{\hangindent=11pt\hangafter=1 \hypertarget{ref-24}{}Xinyu Li, Fayuan Li, Lu Pan, Yuguang Chen, Weihua Peng, Quan Wang, Yajuan Lyu and Yong Zhu. 2020b. \href{https://dblp.org/rec/conf/nlpcc/LiLPCPWLZ20.html}{DuEE: A Large-Scale Dataset for Chinese Event Extraction in Real-World Scenarios}. NLPCC, pages 534–545. \href{https://doi.org/10.1007/978-3-030-60457-8_44}{DOI}.\par}
{\hangindent=11pt\hangafter=1 \hypertarget{ref-25}{}Liquid AI. 2026. \href{https://openrouter.ai/liquid/d1.2}{d1.2 and d1.2-ultra}. Model listings, OpenRouter. \href{https://openrouter.ai/liquid/d1.2-ultra/}{d1.2-ultra}.\par}
{\hangindent=11pt\hangafter=1 \hypertarget{ref-26}{}Alisa Liu, Swabha Swayamdipta, Noah A. Smith and Yejin Choi. 2022. \href{https://aclanthology.org/2022.findings-emnlp.508/}{WANLI: Worker and AI Collaboration for Natural Language Inference Dataset Creation}. Findings of EMNLP, pages 6826–6847.\par}
{\hangindent=11pt\hangafter=1 \hypertarget{ref-27}{}Jie Lou, Yaojie Lu, Dai Dai, Wei Jia, Hongyu Lin, Xianpei Han, Le Sun and Hua Wu. 2023. \href{https://arxiv.org/abs/2301.03282}{Universal Information Extraction as Unified Semantic Matching}. AAAI, pages 13318–13326. \href{https://doi.org/10.1609/AAAI.V37I11.26563}{DOI}.\par}
{\hangindent=11pt\hangafter=1 \hypertarget{ref-28}{}Yaojie Lu, Qing Liu, Dai Dai, Xinyan Xiao, Hongyu Lin, Xianpei Han, Le Sun and Hua Wu. 2022. \href{https://aclanthology.org/2022.acl-long.395/}{Unified Structure Generation for Universal Information Extraction}. ACL, pages 5755–5772.\par}
{\hangindent=11pt\hangafter=1 \hypertarget{ref-29}{}Wenhan Ma, Jianyu Wei, Liang Zhao, Hailin Zhang, Bangjun Xiao, Lei Li, Qibin Yang, Bofei Gao, Yudong Wang, Rang Li, Jinhao Dong, Zhifang Sui and Fuli Luo. 2026. \href{https://arxiv.org/abs/2606.30406}{MOPD: Multi-Teacher On-Policy Distillation for Capability Integration in LLM Post-Training}. arXiv preprint 2606.30406.\par}
{\hangindent=11pt\hangafter=1 \hypertarget{ref-30}{}Xuezhe Ma and Eduard Hovy. 2016. \href{https://aclanthology.org/P16-1101/}{End-to-end Sequence Labeling via Bi-directional LSTM-CNNs-CRF}. ACL, pages 1064–1074.\par}
{\hangindent=11pt\hangafter=1 \hypertarget{ref-31}{}Mary Newhauser and Urchade Zaratiana. 2026. \href{https://fastino.ai/blog/gliner2-5-span-free-information-extraction}{Introducing GLiNER2.5: Efficient Span-Free Information Extraction with Schema-Driven Interface}. Fastino technical blog, August 24.\par}
{\hangindent=11pt\hangafter=1 \hypertarget{ref-32}{}PaddleNLP. 2022. \href{https://github.com/PaddlePaddle/PaddleNLP/blob/develop/slm/model_zoo/uie/README.md}{Universal Information Extraction (UIE)}. PaddleNLP software documentation. \href{https://github.com/PaddlePaddle/PaddleNLP/discussions/2158}{2022 release}.\par}
{\hangindent=11pt\hangafter=1 \hypertarget{ref-33}{}Jared Palmer. 2026. \href{https://github.com/jaredpalmer/kev}{Kev}. GitHub repository (Jev-like decision models) and model cards. \href{https://github.com/jaredpalmer/kev/blob/main/kev/model.py#L1482-L1510}{PointerHead implementation}.\par}
{\hangindent=11pt\hangafter=1 \hypertarget{ref-34}{}Giovanni Paolini, Ben Athiwaratkun, Jason Krone, Jie Ma, Alessandro Achille, Rishita Anubhai, Cicero Nogueira dos Santos, Bing Xiang and Stefano Soatto. 2021. \href{https://arxiv.org/abs/2101.05779}{Structured Prediction as Translation between Augmented Natural Languages}. ICLR. \href{https://openreview.net/forum?id=US-TP-xnXI}{ICLR}.\par}
{\hangindent=11pt\hangafter=1 \hypertarget{ref-35}{}Perplexity. 2026. \href{https://openrouter.ai/perplexity/pplx-decider-v1.3:free}{Decider V1.3}. Model and API description, OpenRouter.\par}
{\hangindent=11pt\hangafter=1 \hypertarget{ref-36}{}Yang Ping, JunYu Lu, Ruyi Gan, Junjie Wang, Yuxiang Zhang, Pingjian Zhang and Jiaxing Zhang. 2023. \href{https://aclanthology.org/2023.acl-long.907/}{UniEX: An Effective and Efficient Framework for Unified Information Extraction via a Span-extractive Perspective}. ACL, pages 16424–16440.\par}
{\hangindent=11pt\hangafter=1 \hypertarget{ref-37}{}Jun Quan, Shian Zhang, Qian Cao, Zizhong Li and Deyi Xiong. 2020. \href{https://aclanthology.org/2020.emnlp-main.67/}{RiSAWOZ: A Large-Scale Multi-Domain Wizard-of-Oz Dataset with Rich Semantic Annotations for Task-Oriented Dialogue Modeling}. EMNLP, pages 930–940.\par}
{\hangindent=11pt\hangafter=1 \hypertarget{ref-38}{}Qwen Team. 2026. \href{https://huggingface.co/Qwen/Qwen3.5-4B-Base}{Qwen3.5 model series}. Hugging Face model cards. \href{https://huggingface.co/Qwen/Qwen3.5-9B-Base}{Qwen3.5-9B-Base}; \href{https://huggingface.co/Qwen/Qwen3.5-27B}{Qwen3.5-27B}.\par}
{\hangindent=11pt\hangafter=1 \hypertarget{ref-39}{}Abhinav Rastogi, Xiaoxue Zang, Srinivas Sunkara, Raghav Gupta and Pranav Khaitan. 2020. \href{https://arxiv.org/abs/1909.05855}{Towards Scalable Multi-Domain Conversational Agents: The Schema-Guided Dialogue Dataset}. AAAI, pages 8689–8696. \href{https://doi.org/10.1609/AAAI.V34I05.6394}{DOI}.\par}
{\hangindent=11pt\hangafter=1 \hypertarget{ref-40}{}Oscar Sainz, Iker García-Ferrero, Rodrigo Agerri, Oier Lopez de Lacalle, German Rigau and Eneko Agirre. 2024. \href{https://proceedings.iclr.cc/paper_files/paper/2024/hash/cda04d7ea67ea1376bf8c6962d8541e0-Abstract-Conference.html}{GoLLIE: Annotation Guidelines Improve Zero-Shot Information-Extraction}. ICLR.\par}
{\hangindent=11pt\hangafter=1 \hypertarget{ref-41}{}ScaleDown. 2026. \href{https://openrouter.ai/scaledown/extract}{Extract}. Model listing, OpenRouter.\par}
{\hangindent=11pt\hangafter=1 \hypertarget{ref-42}{}Zhihong Shao, Peiyi Wang, Qihao Zhu, Runxin Xu, Junxiao Song, Xiao Bi, Haowei Zhang, Mingchuan Zhang, Y. K. Li, Y. Wu and Daya Guo. 2024. \href{https://arxiv.org/abs/2402.03300}{DeepSeekMath: Pushing the Limits of Mathematical Reasoning in Open Language Models}. arXiv preprint 2402.03300.\par}
{\hangindent=11pt\hangafter=1 \hypertarget{ref-43}{}Jianlin Su, Ahmed Murtadha, Shengfeng Pan, Jing Hou, Jun Sun, Wanwei Huang, Bo Wen and Yunfeng Liu. 2022. \href{https://arxiv.org/abs/2208.03054}{Global Pointer: Novel Efficient Span-based Approach for Named Entity Recognition}. arXiv preprint 2208.03054.\par}
{\hangindent=11pt\hangafter=1 \hypertarget{ref-44}{}David Wadden, Ulme Wennberg, Yi Luan and Hannaneh Hajishirzi. 2019. \href{https://aclanthology.org/D19-1585/}{Entity, Relation, and Event Extraction with Contextualized Span Representations}. EMNLP-IJCNLP, pages 5784–5789.\par}
{\hangindent=11pt\hangafter=1 \hypertarget{ref-45}{}Xiao Wang, Weikang Zhou, Can Zu, Han Xia, Tianze Chen, Yuansen Zhang, Rui Zheng, Junjie Ye, Qi Zhang, Tao Gui, Jihua Kang, Jingsheng Yang, Siyuan Li and Chunsai Du. 2023. \href{https://arxiv.org/abs/2304.08085}{InstructUIE: Multi-task Instruction Tuning for Unified Information Extraction}. arXiv preprint 2304.08085.\par}
{\hangindent=11pt\hangafter=1 \hypertarget{ref-46}{}Di Wu, Liang Ding, Fan Lu and Jian Xie. 2020. \href{https://aclanthology.org/2020.emnlp-main.152/}{SlotRefine: A Fast Non-Autoregressive Model for Joint Intent Detection and Slot Filling}. EMNLP, pages 1932–1937.\par}
{\hangindent=11pt\hangafter=1 \hypertarget{ref-47}{}Urchade Zaratiana, Nadi Tomeh, Pierre Holat and Thierry Charnois. 2024. \href{https://aclanthology.org/2024.naacl-long.300/}{GLiNER: Generalist Model for Named Entity Recognition Using Bidirectional Transformer}. NAACL, pages 5364–5376.\par}
{\hangindent=11pt\hangafter=1 \hypertarget{ref-48}{}Urchade Zaratiana, Gil Pasternak, Oliver Boyd, George Hurn-Maloney and Ash Lewis. 2025. \href{https://aclanthology.org/2025.emnlp-demos.10/}{GLiNER2: Schema-Driven Multi-Task Learning for Structured Information Extraction}. EMNLP System Demonstrations, pages 130–140.\par}
{\hangindent=11pt\hangafter=1 \hypertarget{ref-49}{}Su Zhu, Zijian Zhao, Tiejun Zhao, Chengqing Zong and Kai Yu. 2019. \href{https://www.researchgate.net/publication/336626556_CATSLU_The_1st_Chinese_Audio-Textual_Spoken_Language_Understanding_Challenge}{CATSLU: The 1st Chinese Audio-Textual Spoken Language Understanding Challenge}. ICMI. \href{https://doi.org/10.1145/3340555.3356098}{DOI}.\par}
{\hangindent=11pt\hangafter=1 \hypertarget{ref-50}{}Tong Zhu, Junfei Ren, Zijian Yu, Mengsong Wu, Guoliang Zhang, Xiaoye Qu, Wenliang Chen, Zhefeng Wang, Baoxing Huai and Min Zhang. 2023. \href{https://aclanthology.org/2023.emnlp-main.548/}{Mirror: A Universal Framework for Various Information Extraction Tasks}. EMNLP, pages 8861–8876.\par}
\endgroup
\clearpage
\pdfbookmark[0]{Appendix. Supplementary Methods and Results}{bm-sec-appendix}
\section*{\hypertarget{sec-appendix}{}Appendix. Supplementary Methods and Results}
\pdfbookmark[1]{A Training Data and Supervised Fine-tuning}{bm-sec-a}
\subsection*{\hypertarget{sec-a}{}A Training Data and Supervised Fine-tuning}
\pdfbookmark[2]{A.1 Training Data}{bm-sec-a-1}
\subsubsection*{\hypertarget{sec-a-1}{}A.1 Training Data}
The four decision configurations in \hyperlink{tbl-1}{Table 1} use the same composition of joint SFT examples. Taking Qwen3.5-4B as an example, \hyperlink{tbl-a1}{Table A1} reports the number of records per task and the input-token counts after encoding with each architecture. Only the extraction token count depends on the architecture-specific encoding: 294.590 million for UniDecision and 288.308 million for SepDecision.\par
\begin{table}[H]\centering\hypertarget{tbl-a1}{}{\parskip=0pt\fontsize{9.5}{12}\selectfont \raggedright \textbf{Table A1. Task composition and input-token counts for Qwen3.5-4B joint SFT (M denotes millions of tokens).}\par}\vskip3pt
{\par\begingroup\centering\fontsize{9.4}{15.9}\selectfont\setlength{\tabcolsep}{2.3pt}\renewcommand{\arraystretch}{1.0}\setlength{\aboverulesep}{2.1pt}\setlength{\belowrulesep}{2.1pt}\parskip=0pt\begin{adjustbox}{max width=\linewidth}\begin{tabular*}{1\linewidth}{@{\extracolsep{\fill}}lcccc@{}}\toprule[.75pt]
{\bfseries Task} & {\bfseries Records} & {\bfseries \shortstack{Record\\proportion (\%)}} & {\bfseries \shortstack{UniDecision-comp /\\UniDecision tokens (M)}} & {\bfseries \shortstack{SepDecision (BIO) /\\SepDecision tokens (M)}}\\\midrule[.45pt]
Extract & 400,478 & 52.89 & 294.590 & 288.308\\
Choice & 243,827 & 32.20 & 53.306 & 53.306\\
Noul & 91,050 & 12.02 & 36.228 & 36.228\\
Score & 21,840 & 2.88 & 5.650 & 5.650\\
\midrule[.3pt]Total & 757,195 & 100.00 & 389.774 & 383.492\\
\bottomrule[.7pt]\end{tabular*}\end{adjustbox}\par\endgroup}
\end{table}
\pdfbookmark[2]{A.2 Data Augmentation}{bm-sec-a-2}
\subsubsection*{\hypertarget{sec-a-2}{}A.2 Data Augmentation}
For extraction examples containing at least three targets, we permute the target definitions (Schema Permutation). Similarly, for single-choice examples with at least three candidates, we permute the candidate options (Candidate Permutation). After permutation, the corresponding target or candidate indices in the annotations are updated so that span assignments and correct candidate answers remain unchanged.\par
Single-target Augmentation selects one target from a multi-target example and retains its definition and all associated annotated spans. The resulting example is positive if the selected target has annotated spans and negative otherwise. An example in which none of the specified targets has an annotated span is designated All-O. Its ground-truth extraction output is the empty set, and all source tokens have either the null-class or O label, as appropriate to the configuration.\par
\begin{table}[H]\centering\hypertarget{tbl-a2}{}{\parskip=0pt\fontsize{9.5}{12}\selectfont \raggedright \textbf{Table A2. Examples introduced by single-target augmentation and the composition of single-target and All-O examples in the final extraction training set.}\par}\vskip3pt
{\par\begingroup\centering\fontsize{9.45}{15.5}\selectfont\setlength{\tabcolsep}{2.3pt}\renewcommand{\arraystretch}{1.0}\setlength{\aboverulesep}{2.1pt}\setlength{\belowrulesep}{2.1pt}\parskip=0pt\begin{adjustbox}{max width=\linewidth}\begin{tabular*}{0.91\linewidth}{@{\extracolsep{\fill}}lcc@{}}\toprule[.75pt]
{\bfseries Category} & {\bfseries Samples} & {\bfseries Share (\%)}\\\midrule[.45pt]
Added single-target samples & 87,314 & 21.80\\
\hspace{1em}Added positives & 75,300 & —\\
\hspace{1em}Added negatives & 12,014 & —\\
\midrule[.3pt]Single-target samples (final) & 115,325 & 28.80\\
All-O samples (final) & 71,445 & 17.84\\
Single-target All-O samples (final) & 12,192 & —\\
\bottomrule[.7pt]\end{tabular*}\end{adjustbox}\par\endgroup}
\vskip3pt{\parskip=0pt\fontsize{9.5}{12}\selectfont \raggedright All reported proportions use the 400,478 extraction examples as the denominator. The 12,192 single-target negative examples in the final training set are all All-O examples; 12,014 of these are introduced by single-target augmentation.\par}
\end{table}
\pdfbookmark[2]{A.3 Input Representation}{bm-sec-a-3}
\subsubsection*{\hypertarget{sec-a-3}{}A.3 Input Representation}
In \hyperlink{fig-2}{Figure 2}, the representations at source tokens, ends of target definitions, and the DECIDE position are $h_t^c$, $h_j$, and $h_d$, respectively. Competitive extraction introduces an additional definition for the null class $d_0$, whose end-position representation is $h_0$. For non-competitive extraction, both architectures predict membership independently for each target. UniDecision computes matching scores using $h_j$ and $h_t^c$, while SepDecision additionally incorporates $h_d$ into the target conditioning vector.\par
Source spans are annotated as half-open character intervals $[b,e)$. The annotations are mapped to source tokens for training, and the predicted token ranges are mapped back to character intervals during decoding. For Chinese input to Qwen3.5-4B, we use boundary-aware pretokenization. In the same alignment assessment ($n=619{,}542$), the mismatch rate between token boundaries and annotated boundaries falls from 5.20\% to 0.31\%. This rate measures whether annotation boundaries can be represented by token boundaries; strict span matching additionally requires the model to predict the correct target and interval.\par
\pdfbookmark[2]{A.4 Training Configuration and Supervision}{bm-sec-a-4}
\subsubsection*{\hypertarget{sec-a-4}{}A.4 Training Configuration and Supervision}
For each backbone and configuration, extraction-only SFT and joint SFT are independently initialized from the same decision model after sequence-level intermediate training. \hyperlink{tbl-a3}{Table A3} lists common Qwen3.5-4B joint SFT settings, and \hyperlink{tbl-a4}{Table A4} reports the form of supervision and training budget for each configuration.\par
\begin{table}[H]\centering\hypertarget{tbl-a3}{}{\parskip=0pt\fontsize{9.5}{12}\selectfont \raggedright \textbf{Table A3. Joint SFT hyperparameters common to the Qwen3.5-4B configurations.}\par}\vskip3pt
{\par\begingroup\centering\fontsize{9.5}{15.6}\selectfont\setlength{\tabcolsep}{2.3pt}\renewcommand{\arraystretch}{1.0}\setlength{\aboverulesep}{2.1pt}\setlength{\belowrulesep}{2.1pt}\parskip=0pt\begin{adjustbox}{max width=\linewidth}\begin{tabular*}{0.78\linewidth}{@{\extracolsep{\fill}}lc@{}}\toprule[.75pt]
{\bfseries Setting} & {\bfseries Value}\\\midrule[.45pt]
LoRA rank & 16\\
LoRA alpha & 32\\
LoRA dropout & 0.05\\
Projection dimension & 256\\
Optimizer & AdamW\\
Initial learning rate & $2\times 10^{-5}$\\
Weight decay & 0.01\\
Gradient clipping & 1.0\\
Maximum sequence length & 32,768\\
\bottomrule[.7pt]\end{tabular*}\end{adjustbox}\par\endgroup}
\end{table}
\textbf{Supervised objectives.} When there is a unique correct candidate, let $y$ denote its index, $z_j$ the candidate scores, and $t_j=\mathbb I(j=y)$ the one-hot target. Cross-entropy (CE) operates on the normalized candidate distribution, whereas binary cross-entropy with one-hot targets (one-hot BCE) is computed independently for each candidate and then aggregated. The two objectives are
\[
\mathcal L_{\mathrm{seq}}^{\mathrm{CE}}=-\log\operatorname{softmax}(z)_y,\qquad
\mathcal L_{\mathrm{seq}}^{\mathrm{BCE}}=\operatorname{Reduce}_j\ell_{\mathrm{BCE}}(t_j,\sigma(z_j)),
\]
\[
\ell_{\mathrm{BCE}}(t,p)=-t\log p-(1-t)\log(1-p).
\]
When using one-hot BCE, the sigmoid function is applied independently to each candidate score during training. Inference still uses softmax normalization over the candidate set as described in \hyperlink{sec-3-1}{Section 3.1}.\par
Competitive extraction assigns a target or the null class to each valid source token. For each target–token pair, non-competitive UniDecision predicts membership probabilities through sigmoid, while SepDecision predicts IO or BIO label distributions through softmax. The extraction label losses for these three cases are
\[
\begin{aligned}
\mathcal L_{\mathrm{cls}}^{\mathrm{comp}}&=\operatorname{Reduce}_t[-w_{y_t}\log p_{t,y_t}^{\mathrm{comp}}],\\
\mathcal L_{\mathrm{cls}}^{\mathrm{ind}}&=\operatorname{Reduce}_{j,t}[w_{j,t}\ell_{\mathrm{BCE}}(y_{j,t},p_{j,t}^{\mathrm{ind}})],\\
\mathcal L_{\mathrm{cls}}^{\mathrm{sep}}&=\operatorname{Reduce}_{t,j}[-w_{y_{t,j}}\log p_{t,j}(y_{t,j})].
\end{aligned}
\]
Here, $y_t$ is the target index or null-class label; $y_{j,t}$ indicates whether token $t$ belongs to target $j$; $y_{t,j}$ denotes an IO or BIO label; and $w$ denotes class or positive/negative example weights. Losses are computed only over annotated, non-padding units. With optional target-presence and ranking losses, the extraction objective becomes
\[
\mathcal L_{\mathrm{ext}}=\mathcal L_{\mathrm{cls}}+\lambda_{\mathrm{pres}}\mathcal L_{\mathrm{pres}}+\lambda_{\mathrm{rank}}\mathcal L_{\mathrm{rank}}.
\]
The target-presence term supervises whether each target has a corresponding span, and the ranking term constrains the relative ordering of membership scores. Weights of unused auxiliary terms are set to zero. Under 4B joint SFT, the two non-competitive IO configurations have the same number of epochs, optimization steps, and learning-rate schedule, but use different extraction label losses. Of these two configurations, only UniDecision uses target-presence and ranking supervision (\hyperlink{tbl-a4}{Table A4}).\par
\begin{table}[H]\centering\hypertarget{tbl-a4}{}{\parskip=0pt\fontsize{9.5}{12}\selectfont \raggedright \textbf{Table A4. Supervision and training budgets for Qwen3.5-4B joint SFT.}\par}\vskip3pt
{\par\begingroup\centering\fontsize{9.5}{15.35}\selectfont\setlength{\tabcolsep}{2.3pt}\renewcommand{\arraystretch}{1.0}\setlength{\aboverulesep}{2.1pt}\setlength{\belowrulesep}{2.1pt}\parskip=0pt\begin{adjustbox}{max width=\linewidth}\begin{tabular*}{1\linewidth}{@{\extracolsep{\fill}}lcccc@{}}\toprule[.75pt]
{\bfseries Setting} & {\bfseries UniDecision-comp} & {\bfseries UniDecision} & {\bfseries SepDecision (BIO)} & {\bfseries SepDecision}\\\midrule[.45pt]
Sequence loss & CE & One-hot BCE & One-hot BCE & One-hot BCE\\
Extraction loss & CE & Multi-label BCE & BIO CE & IO CE\\
Presence / ranking & 0.3 / 0.3 & 0.3 / 0.3 & 0 / 0 & 0 / 0\\
Batch format & Packing & Row & Row & Row\\
Global batch & 128 packs & 256 rows & 256 rows & 256 rows\\
Epochs & 3 & 6 & 6 & 6\\
Steps & 4,962 & 17,742 & 17,742 & 17,742\\
LR schedule & Cosine & Constant & Constant & Constant\\
\bottomrule[.7pt]\end{tabular*}\end{adjustbox}\par\endgroup}
\vskip3pt{\parskip=0pt\fontsize{9.5}{12}\selectfont \raggedright Packs are counted in packed input units, whereas rows are counted in individual training examples. Presence / ranking reports $\lambda_{\mathrm{pres}}$ and $\lambda_{\mathrm{rank}}$. The initial learning rate is identical across the four configurations (\hyperlink{tbl-a3}{Table A3}); only UniDecision-comp uses a cosine schedule, while the other configurations use a constant learning rate.\par}
\end{table}
\pdfbookmark[1]{B SDPT Stage I: Reward-guided Optimization}{bm-sec-b}
\subsection*{\hypertarget{sec-b}{}B SDPT Stage I: Reward-guided Optimization}
The first stage uses extraction data exclusively. For a given input, the model obtains local label distributions in a single forward pass and samples $G$ complete predictions. The $g$-th prediction $A_g$ is decoded into the span set $Y_g$. Let $Y^*$ denote the ground-truth span set. We calculate rewards according to \hyperlink{eq-9}{Eq. (9)}, defining set F1 as follows when at least one of $U$ and $V$ is non-empty:
\[
R_g=0.75F_{\mathrm{extract}}(Y_g,Y^*)+0.25F_{\mathrm{presence}}(Y_g,Y^*),\qquad
F(U,V)=\frac{2|U\cap V|}{|U|+|V|}.
\]
When both sets are empty, we define $F(\varnothing,\varnothing)=1$. For target-presence rewards, we construct the sets of distinct targets represented by at least one predicted and at least one annotated span, respectively, counting each target only once per set. Their F1 score defines the target-presence reward $F_{\mathrm{presence}}$.\par
On Ling-3.0-Tiny, both the IO and BIO configurations of SepDecision compute the extraction reward $F_{\mathrm{extract}}$ using per-target token-coverage F1; the other six configurations use strict span F1. Token-coverage F1 compares the sets of covered positions for each target and then averages equally across the included targets:
\[
F_{\mathrm{cov}}=\frac{1}{|\mathcal K^+|}\sum_{k\in\mathcal K^+}F(\widehat U_k,U_k).
\]
Here, $\widehat U_k$ and $U_k$ are the sets of source-token positions covered by the predicted and annotated spans for target $k$, respectively. The mean includes only targets in $\mathcal K^+=\{k:\widehat U_k\cup U_k\ne\varnothing\}$. If $\mathcal K^+=\varnothing$, we set $F_{\mathrm{cov}}=1$. For example, merging two adjacent annotated spans of the same target without a gap leaves the set of covered tokens unchanged, but the merged span fails to match either annotated span exactly. Final evaluation uses strict target and source-boundary matching for every configuration.\par
\begin{figure}[H]\centering\hypertarget{fig-b1}{}\includegraphics[width=1\linewidth,height=0.79\textheight,keepaspectratio]{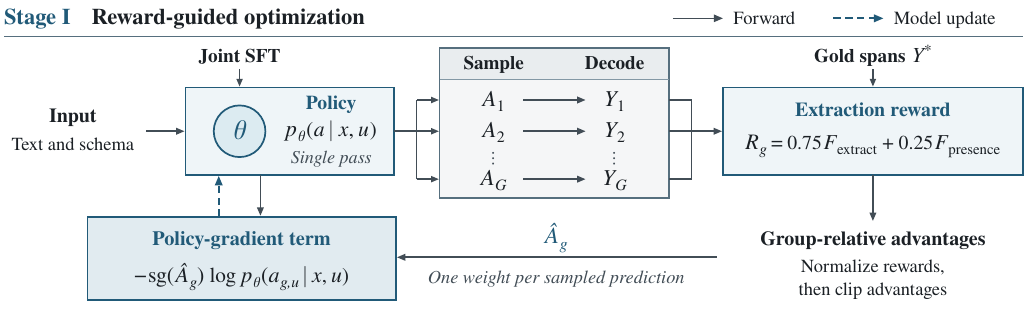}\par\vskip4pt
{\parskip=0pt\fontsize{9.5}{12}\selectfont \raggedright \textbf{Figure B1.} Reward-guided optimization in the first SDPT stage. The model samples $A_1,\ldots,A_G$ from local distributions obtained in a single forward pass and decodes the assignments into span sets $Y_1,\ldots,Y_G$, respectively. Each prediction receives a reward based on extraction and target-presence quality; all valid local actions within that prediction share its group-relative advantage.\par}\end{figure}
For each input, the rewards are standardized within the group and the resulting advantages are clipped, producing $\widehat A_g=\operatorname{Clip}(\operatorname{StdNorm}(R_g;R_{1:G}))$, which weights the log probabilities of valid sampled actions. The reference distribution is obtained by applying the frozen SFT head to the current backbone representations and is used to constrain the local label distributions. When high-reward auxiliary supervision is enabled, the best prediction in the sampled group serves as an additional supervision target if its reward is at least as high as that of the greedy prediction.\par
\hyperlink{tbl-b1}{Table B1} summarizes the reward optimization hyperparameters of the eight configurations on 4B and Tiny. The first-stage checkpoint selected according to extraction performance initializes the student in the second stage (\hyperlink{sec-4-1}{Section 4.1}).\par
\begin{table}[H]\centering\hypertarget{tbl-b1}{}{\parskip=0pt\fontsize{9.5}{12}\selectfont \raggedright \textbf{Table B1. Group sampling and reward optimization hyperparameters for each configuration in the first stage of SDPT.}\par}\vskip3pt
{\par\begingroup\centering\fontsize{9.15}{14.75}\selectfont\setlength{\tabcolsep}{2.3pt}\renewcommand{\arraystretch}{1.0}\setlength{\aboverulesep}{2.1pt}\setlength{\belowrulesep}{2.1pt}\parskip=0pt\begin{adjustbox}{max width=\linewidth}\begin{tabular*}{1\linewidth}{@{\extracolsep{\fill}}llcccccc@{}}\toprule[.75pt]
{\bfseries Backbone} & {\bfseries Configuration} & {\bfseries Group size} & {\bfseries Temp.} & {\bfseries Adv. clip} & {\bfseries Ref. KL} & {\bfseries Entropy} & {\bfseries High-reward}\\\midrule[.45pt]
Qwen3.5-4B & UniDecision-comp & 32 & 2.0 & 1 & 0.05 & 0.05 & 0.50\\
 & UniDecision & 32 & 2.0 & 1 & 0.05 & 0.05 & 0.50\\
 & SepDecision (BIO) & 24 & 1.0 & 10 & 0.01 & 0 & 0\\
 & SepDecision & 32 & 1.5 & 1 & 0.05 & 0.05 & 0.35\\
\midrule[.3pt]Ling-3.0-Tiny & UniDecision-comp & 24 & 1.0 & 10 & 0.01 & 0 & 0\\
 & UniDecision & 32 & 2.0 & 1 & 0.05 & 0.05 & 0.50\\
 & SepDecision (BIO) & 24 & 1.0 & 10 & 0.01 & 0 (floor) & 0\\
 & SepDecision & 16 & 1.0 & 1 & 0.05 & 0 & 0\\
\bottomrule[.7pt]\end{tabular*}\end{adjustbox}\par\endgroup}
\vskip3pt{\parskip=0pt\fontsize{9.5}{12}\selectfont \raggedright Group size is the number of samples $G$ per input. Temp. and Adv. clip denote the local label sampling temperature and clipping threshold of the group-relative advantage, respectively. Ref. KL, Entropy, and High-reward correspond to $\beta$, $\eta_H$, and $\lambda_{\mathrm{HR}}$ in \hyperlink{eq-10}{Eq. (10)}. For Tiny SepDecision (BIO), $\eta_H=0$, with an additional penalty $\mathcal L_{\mathrm{floor}}=0.1\max(0,0.25-H_{\mathrm{pol}})$. The penalty is positive only when policy entropy $H_{\mathrm{pol}}$ is below 0.25.\par}
\end{table}
\pdfbookmark[1]{C SDPT Stage II: Teacher-guided Distillation}{bm-sec-c}
\subsection*{\hypertarget{sec-c}{}C SDPT Stage II: Teacher-guided Distillation}
The second stage uses a single teacher. The student is initialized from the RL checkpoint selected according to extraction performance, and the teacher is the frozen 27B SFT model. We apply constrained random label substitutions to the student's greedy prediction. According to \hyperlink{eq-11}{Eq. (11)}, a unit is selected only when its label changes and the teacher distribution can be aligned. The substitutions serve solely to choose distillation units; they are not evidence that the original predictions at those units were incorrect.\par
\begin{figure}[H]\centering\hypertarget{fig-c1}{}\includegraphics[width=1\linewidth,height=0.79\textheight,keepaspectratio]{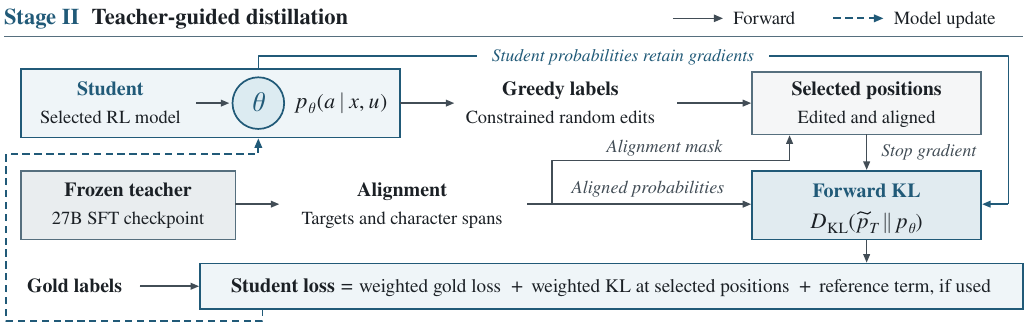}\par\vskip4pt
{\parskip=0pt\fontsize{9.5}{12}\selectfont \raggedright \textbf{Figure C1.} Single-teacher decision distillation in the second SDPT stage. Forward KL divergence from teacher to student is calculated only at the selected units. Ground-truth label supervision is retained at all original supervised units. Gradients do not pass through discrete selection and instead flow through the student's label probabilities for the original input, updating only student parameters. When reference regularization is enabled, the loss also includes $\mathcal R_{\mathrm D}$ from \hyperlink{eq-13}{Eq. (13)}.\par}\end{figure}
Extraction targets are aligned between the teacher and student according to their semantic definitions. When their tokenizations differ, we first identify candidate token correspondences according to overlaps of their source character intervals. Let the student and teacher token intervals be $[b_i,e_i)$ and $[b_j^T,e_j^T)$, respectively, with overlap length $\max(0,\min(e_i,e_j^T)-\max(b_i,b_j^T))$. After alignment, the teacher distribution is mapped to the label space of the corresponding student unit. Annotated units that cannot be aligned still receive ground-truth label supervision.\par
For the binary label distributions of non-competitive UniDecision, \hyperlink{eq-12}{Eq. (12)} can be written explicitly as
\[
D_{\mathrm{KL}}(\operatorname{Bern}(\widetilde p_T)\|\operatorname{Bern}(p_S))
=\widetilde p_T\log\frac{\widetilde p_T}{p_S}
+(1-\widetilde p_T)\log\frac{1-\widetilde p_T}{1-p_S}.
\]
Here, $\widetilde p_T$ and $p_S$ are the probabilities assigned to label $\mathrm I$ by the aligned teacher and student distributions, respectively. The competitive configuration computes KL divergence over the extraction targets and the null class, whereas SepDecision computes it over the IO or BIO labels for each target. For a fixed original input and aligned teacher–student distributions, the term $\ell^{\mathrm D}_u(x)$ in \hyperlink{eq-12}{Eq. (12)} does not depend on the edit index. Distillation weights for repeated selections of the same unit in \hyperlink{eq-13}{Eq. (13)} can be combined as $W_{x,u}=\sum_{g:\,u\in\mathcal E_g(x)}w^{\mathrm D}_{x,g,u}$. After distillation, the student retains its original label space and span decoding rules; the teacher is not needed at inference time.\par
\pdfbookmark[1]{D Additional Experimental Results}{bm-sec-d}
\subsection*{\hypertarget{sec-d}{}D Additional Experimental Results}
\pdfbookmark[2]{D.1 Benchmarks and Evaluation Metrics}{bm-sec-d-1}
\subsubsection*{\hypertarget{sec-d-1}{}D.1 Benchmarks and Evaluation Metrics}
Each evaluation uses all samples in the specified evaluation set. The results describe performance under the current data partitions rather than estimating generalization after excluding near-duplicates between the training and evaluation sets. Scores are expressed as percentages, with differences reported in percentage points (pp).\par
The information extraction evaluation covers SGD (\hyperlink{ref-39}{Rastogi et al., 2020}), ATIS (\hyperlink{ref-16}{Hemphill et al., 1990}), SNIPS (\hyperlink{ref-10}{Coucke et al., 2018}), FinSlot (financial information extraction), MASSIVE-en and MASSIVE-zh (\hyperlink{ref-14}{FitzGerald et al., 2023}), DuEE (\hyperlink{ref-24}{Li et al., 2020b}), CATSLU and its speech-recognition transcription variant CATSLU-ASR (\hyperlink{ref-49}{Zhu et al., 2019}), and RiSAWOZ-ID, the in-domain evaluation set of RiSAWOZ (\hyperlink{ref-37}{Quan et al., 2020}). Strict span matching requires the predicted target type and source character interval to match the annotation. Multiple occurrences of the same field value correspond to distinct intervals, so identical text alone is insufficient. Let the numbers of correctly matched, spurious, and missing spans on the $b$-th evaluation be $TP_b$, $FP_b$, and $FN_b$, respectively. Macro-F1 averages strict span F1 equally over the ten benchmarks, while Micro-F1 computes F1 from the pooled counts:
\[
F_{1,b}=\frac{2TP_b}{2TP_b+FP_b+FN_b},\qquad
F_{1,\mathrm{macro}}=\frac{1}{B}\sum_{b=1}^B F_{1,b},\quad B=10,
\]
\[
F_{1,\mathrm{micro}}=\frac{2\sum_b TP_b}{2\sum_b TP_b+\sum_b FP_b+\sum_b FN_b}.
\]
Single-choice benchmarks comprise SemIf-144, Scienthoon-pooled, WANLI-256 (\hyperlink{ref-26}{Liu et al., 2022}), TypeSafe-102, JevBench-231, BANKING77-3080 (\hyperlink{ref-05}{Casanueva et al., 2020}), Transfer-v9, Decision-v7, Transfer-v4, MASSIVE-en (\hyperlink{ref-14}{FitzGerald et al., 2023}), Nimble-282, and JEVal. Predictions select the highest-scoring candidate. For an evaluation set or a separately scored partition $u$, accuracy is $a_u=N_u^{\mathrm{correct}}/N_u$, where $N_u$ is the number of questions included in that scoring run. The Decision-v7 and Transfer-v4 scores take the equally weighted mean of their respective two partition accuracies, and Transfer-v9 contributes a single score. Denoting the result of the $b$-th single-choice evaluation by $\mathrm{Acc}_b$, the overall accuracy is $\mathrm{Acc.}=\frac{1}{12}\sum_{b=1}^{12}\mathrm{Acc}_b$.\par
\pdfbookmark[2]{D.2 Main Results and Single-choice Breakdowns}{bm-sec-d-2}
\subsubsection*{\hypertarget{sec-d-2}{}D.2 Main Results and Single-choice Breakdowns}
\begin{table}[H]\centering\hypertarget{tbl-d1-a}{}{\parskip=0pt\fontsize{9.5}{12}\selectfont \raggedright \textbf{Table D1(a). Information extraction performance (\%) of jointly trained UniDecision (non-competitive IO) and external baselines.} Gen. denotes a generative baseline. The reported scores reflect the combined effects of each model's task adaptation, output representation, and source localization method.\par}\vskip3pt
{\par\begingroup\centering\fontsize{9.8}{17.5}\selectfont\setlength{\tabcolsep}{2.3pt}\renewcommand{\arraystretch}{1.0}\setlength{\aboverulesep}{2.1pt}\setlength{\belowrulesep}{2.1pt}\parskip=0pt\begin{adjustbox}{max width=\linewidth}\begin{tabular*}{0.91\linewidth}{@{\extracolsep{\fill}}lcc@{}}\toprule[.75pt]
{\bfseries Model} & {\bfseries Macro-F1} & {\bfseries Micro-F1}\\\midrule[.45pt]
Qwen3.5-4B (Gen.) & 46.09 & 52.42\\
Qwen3.5-9B (Gen.) & 55.85 & 59.31\\
Qwen3.5-27B (Gen.) & 65.07 & 70.46\\
ScaleDown Extract & 46.71 & 65.44\\
Clairic & 16.31 & 24.90\\
liquid/d1.2 & 33.83 & 55.68\\
liquid/d1.2-ultra & 37.61 & 51.10\\
perplexity/pplx-decider-v1.3 & 35.80 & 57.85\\
\midrule[.3pt]UniDecision (Ling-3.0-Tiny) & 67.19 & 67.35\\
UniDecision (Qwen3.5-4B) & 80.13 & 76.93\\
UniDecision (Qwen3.5-9B) & 76.99 & 74.76\\
UniDecision (Qwen3.5-27B) & 84.02 & 81.64\\
\bottomrule[.7pt]\end{tabular*}\end{adjustbox}\par\endgroup}
\end{table}
\begin{table}[H]\centering\hypertarget{tbl-d1-b}{}{\parskip=0pt\fontsize{9.5}{12}\selectfont \raggedright \textbf{Table D1(b). Mean accuracy (\%) across twelve single-choice evaluations for jointly trained UniDecision (non-competitive IO) and external baselines.}\par}\vskip3pt
{\par\begingroup\centering\fontsize{9.8}{17.3}\selectfont\setlength{\tabcolsep}{2.3pt}\renewcommand{\arraystretch}{1.0}\setlength{\aboverulesep}{2.1pt}\setlength{\belowrulesep}{2.1pt}\parskip=0pt\begin{adjustbox}{max width=\linewidth}\begin{tabular*}{0.91\linewidth}{@{\extracolsep{\fill}}lc@{}}\toprule[.75pt]
{\bfseries Model} & {\bfseries Acc.}\\\midrule[.45pt]
start-lux-27b & 87.27\\
Fastino/GLiDE & 87.24\\
d3-27B & 87.13\\
Cloudflare Clef-27B & 87.04\\
PPLX-27B & 86.61\\
MS Decision-1 & 86.16\\
SII-Decision-27B & 84.89\\
Jev 1.13.0 & 84.72\\
d3-mini-4B & 84.09\\
start-lux-4b & 83.71\\
OpenJev-27B & 82.79\\
H2O-4B & 82.71\\
Kev-9B & 79.23\\
SII-Decision-4B & 78.66\\
OpenJev-9B & 77.83\\
NeoHorse-4B & 77.53\\
\midrule[.3pt]UniDecision (Ling-3.0-Tiny) & 84.85\\
UniDecision (Qwen3.5-4B) & 82.60\\
UniDecision (Qwen3.5-9B) & 82.36\\
UniDecision (Qwen3.5-27B) & 88.17\\
\bottomrule[.7pt]\end{tabular*}\end{adjustbox}\par\endgroup}
\vskip3pt{\parskip=0pt\fontsize{9.5}{12}\selectfont \raggedright For the models shown in \hyperlink{fig-7}{Figure 7}, per-benchmark results of 9B and 27B appear in the Uni columns of \hyperlink{tbl-d2-b}{Table D2(b)}, and those for 4B and Tiny appear in the Uni/SFT columns of \hyperlink{tbl-d8}{Tables D8} and \hyperlink{tbl-d10}{D10}, respectively. \hyperlink{tbl-d2-a}{Table D2(a)} separately lists competitive configurations for all four backbones. \hyperlink{tbl-d3-a}{Tables D3(a)}–\hyperlink{tbl-d3-b}{(b)} give the per-benchmark results for external single-choice baselines. The mean single-choice accuracy in this paper covers twelve evaluations, whereas the public 4B SepDecision (BIO) model card aggregates fifteen; their mean scores should not be directly compared.\par}
\end{table}
\begin{table}[H]\centering\hypertarget{tbl-d2-a}{}{\parskip=0pt\fontsize{9.5}{12}\selectfont \raggedright \textbf{Table D2(a). Accuracy on twelve single-choice evaluations and the equally weighted mean (\%) for jointly trained UniDecision-comp models.}\par}\vskip3pt
{\par\begingroup\centering\fontsize{9.3}{13.2}\selectfont\setlength{\tabcolsep}{2.3pt}\renewcommand{\arraystretch}{1.0}\setlength{\aboverulesep}{2.1pt}\setlength{\belowrulesep}{2.1pt}\parskip=0pt\begin{adjustbox}{max width=\linewidth}\begin{tabular*}{1\linewidth}{@{\extracolsep{\fill}}lcccc@{}}\toprule[.75pt]
{\bfseries Benchmark} & {\bfseries Qwen3.5-4B} & {\bfseries Qwen3.5-9B} & {\bfseries Qwen3.5-27B} & {\bfseries Ling-3.0-Tiny}\\\midrule[.45pt]
SemIf-144 & 91.67 & 92.36 & 99.31 & 90.97\\
Scienthoon-pooled & 72.05 & 72.05 & 80.30 & 73.77\\
WANLI-256 & 71.48 & 70.31 & 76.56 & 71.88\\
TypeSafe-102 & 89.22 & 85.29 & 93.14 & 77.45\\
JevBench-231 & 87.01 & 85.71 & 90.94 & 90.48\\
BANKING77-3080 & 90.16 & 84.51 & 92.24 & 93.64\\
Transfer-v9 & 75.00 & 77.34 & 84.61 & 80.11\\
Decision-v7 & 86.40 & 86.66 & 88.02 & 84.76\\
Transfer-v4 & 80.95 & 83.54 & 87.04 & 83.54\\
MASSIVE-en & 82.29 & 85.71 & 85.14 & 84.86\\
Nimble-282 & 90.43 & 90.43 & 95.04 & 89.72\\
JEVal & 72.62 & 74.61 & 82.93 & 96.64\\
\midrule[.3pt]Mean Acc. & 82.44 & 82.38 & 87.94 & 84.82\\
\bottomrule[.7pt]\end{tabular*}\end{adjustbox}\par\endgroup}
\end{table}
\begin{table}[H]\centering\hypertarget{tbl-d2-b}{}{\parskip=0pt\fontsize{9.5}{12}\selectfont \raggedright \textbf{Table D2(b). Per-benchmark single-choice accuracy and the equally weighted mean (\%) for the four decision configurations on 9B and 27B after joint SFT.}\par}\vskip3pt
{\par\begingroup\centering\fontsize{9.2}{13.2}\selectfont\setlength{\tabcolsep}{2.3pt}\renewcommand{\arraystretch}{1.0}\setlength{\aboverulesep}{2.1pt}\setlength{\belowrulesep}{2.1pt}\parskip=0pt\begin{adjustbox}{max width=\linewidth}\begin{tabular*}{1\linewidth}{@{\extracolsep{\fill}}l!{\hspace{4pt}}cccc!{\hspace{4pt}}cccc@{}}\toprule[.75pt]\multicolumn{1}{c}{\bfseries } & \multicolumn{4}{c}{\bfseries Qwen3.5-9B} & \multicolumn{4}{c}{\bfseries Qwen3.5-27B}\\\cmidrule(lr){2-5}\cmidrule(lr){6-9}
{\bfseries Benchmark} & {\bfseries Uni-comp} & {\bfseries Uni} & {\bfseries Sep-BIO} & {\bfseries Sep} & {\bfseries Uni-comp} & {\bfseries Uni} & {\bfseries Sep-BIO} & {\bfseries Sep}\\\midrule[.45pt]
SemIf-144 & 92.36 & 90.97 & 94.44 & 95.14 & 99.31 & 99.31 & 99.31 & 99.31\\
Scienthoon-pooled & 72.05 & 74.11 & 70.68 & 75.26 & 80.30 & 81.90 & 81.56 & 81.33\\
WANLI-256 & 70.31 & 71.48 & 72.66 & 71.88 & 76.56 & 75.39 & 76.56 & 75.00\\
TypeSafe-102 & 85.29 & 84.31 & 90.20 & 86.27 & 93.14 & 90.20 & 93.14 & 93.14\\
JevBench-231 & 85.71 & 86.58 & 86.15 & 84.85 & 90.94 & 91.34 & 91.77 & 91.77\\
BANKING77-3080 & 84.51 & 84.09 & 83.21 & 83.31 & 92.24 & 91.85 & 91.69 & 91.66\\
Transfer-v9 & 77.34 & 79.16 & 80.50 & 79.64 & 84.61 & 84.42 & 84.13 & 84.89\\
Decision-v7 & 86.66 & 85.96 & 85.00 & 86.06 & 88.02 & 88.28 & 87.46 & 88.48\\
Transfer-v4 & 83.54 & 82.24 & 83.31 & 82.24 & 87.04 & 87.96 & 87.81 & 87.88\\
MASSIVE-en & 85.71 & 85.71 & 86.57 & 84.86 & 85.14 & 88.57 & 86.57 & 86.00\\
Nimble-282 & 90.43 & 90.07 & 91.84 & 91.84 & 95.04 & 96.10 & 96.81 & 96.10\\
JEVal & 74.61 & 73.61 & 73.82 & 73.95 & 82.93 & 82.73 & 82.67 & 82.74\\
\midrule[.3pt]Mean Acc. & 82.38 & 82.36 & 83.20 & 82.94 & 87.94 & 88.17 & 88.29 & 88.19\\
\bottomrule[.7pt]\end{tabular*}\end{adjustbox}\par\endgroup}
\vskip3pt{\parskip=0pt\fontsize{9.5}{12}\selectfont \raggedright Uni-comp, Uni, Sep-BIO, and Sep denote UniDecision-comp, UniDecision, SepDecision (BIO), and SepDecision, respectively. Both Uni and Sep use non-competitive IO labeling.\par}
\end{table}
\begin{table}[H]\centering\hypertarget{tbl-d3-a}{}{\parskip=0pt\fontsize{9.5}{12}\selectfont \raggedright \textbf{Table D3(a). Accuracy (\%) of external single-choice baselines on the first six evaluations.}\par}\vskip3pt
{\par\begingroup\centering\fontsize{9.1}{13.2}\selectfont\setlength{\tabcolsep}{2.3pt}\renewcommand{\arraystretch}{1.0}\setlength{\aboverulesep}{2.1pt}\setlength{\belowrulesep}{2.1pt}\parskip=0pt\begin{adjustbox}{max width=\linewidth}\begin{tabular*}{1\linewidth}{@{\extracolsep{\fill}}lcccccc@{}}\toprule[.75pt]
{\bfseries Model} & {\bfseries SemIf} & {\bfseries Scienthoon} & {\bfseries WANLI} & {\bfseries TypeSafe} & {\bfseries JevBench} & {\bfseries BANKING77}\\\midrule[.45pt]
start-lux-27b & 97.22 & 77.89 & 78.91 & 88.24 & 90.48 & 90.45\\
Fastino/GLiDE & 96.53 & 78.92 & 80.47 & 90.20 & 92.64 & 81.14\\
d3-27B & 95.83 & 76.86 & 76.86 & 90.20 & 89.18 & 91.53\\
Cloudflare Clef-27B & 92.36 & 90.26 & 74.22 & 89.22 & 87.88 & 94.38\\
PPLX-27B & 96.53 & 78.35 & 77.73 & 90.20 & 89.18 & 80.36\\
MS Decision-1 & 98.61 & 79.38 & 76.56 & 87.25 & 91.77 & 88.02\\
SII-Decision-27B & 97.92 & 76.75 & 76.17 & 88.24 & 87.45 & 80.45\\
Jev 1.13.0 & 96.53 & 75.03 & 75.39 & 88.24 & 86.15 & 80.65\\
d3-mini-4B & 94.44 & 78.92 & 74.22 & 83.33 & 81.82 & 92.40\\
start-lux-4b & 93.75 & 74.91 & 74.22 & 87.25 & 87.88 & 89.03\\
OpenJev-27B & 98.61 & 74.34 & 78.91 & 87.25 & 87.45 & 76.14\\
H2O-4B & 93.75 & 75.83 & 74.22 & 81.37 & 87.45 & 91.04\\
Kev-9B & 91.67 & 76.40 & 69.53 & 70.59 & 76.19 & 86.14\\
SII-Decision-4B & 90.28 & 74.57 & 69.53 & 87.25 & 80.09 & 74.06\\
OpenJev-9B & 95.83 & 79.84 & 70.70 & 85.29 & 76.19 & 70.06\\
NeoHorse-4B & 88.19 & 72.05 & 73.44 & 62.75 & 75.32 & 84.87\\
\bottomrule[.7pt]\end{tabular*}\end{adjustbox}\par\endgroup}
\end{table}
\begin{table}[H]\centering\hypertarget{tbl-d3-b}{}{\parskip=0pt\fontsize{9.5}{12}\selectfont \raggedright \textbf{Table D3(b). Accuracy (\%) of external single-choice baselines on the remaining six evaluations and the equally weighted mean across all twelve.}\par}\vskip3pt
{\par\begingroup\centering\fontsize{9.05}{12.03}\selectfont\setlength{\tabcolsep}{2.1pt}\renewcommand{\arraystretch}{1.0}\setlength{\aboverulesep}{2.1pt}\setlength{\belowrulesep}{2.1pt}\parskip=0pt\begin{adjustbox}{max width=\linewidth}\begin{tabular*}{1\linewidth}{@{\extracolsep{\fill}}lccccccc@{}}\toprule[.75pt]
{\bfseries Model} & {\bfseries Transfer-v9} & {\bfseries Decision-v7} & {\bfseries Transfer-v4} & {\bfseries MASSIVE-en} & {\bfseries Nimble} & {\bfseries JEVal} & {\bfseries Mean Acc.}\\\midrule[.45pt]
start-lux-27b & 83.84 & 87.375 & 90.090 & 87.14 & 95.04 & 80.61 & 87.27\\
Fastino/GLiDE & 84.03 & 85.400 & 88.185 & 90.00 & 97.16 & 82.21 & 87.24\\
d3-27B & 81.06 & 86.005 & 89.250 & 89.14 & 97.16 & 82.46 & 87.13\\
Cloudflare Clef-27B & 82.12 & 87.415 & 87.270 & 90.29 & 91.49 & 77.53 & 87.04\\
PPLX-27B & 84.70 & 84.465 & 89.175 & 92.00 & 97.52 & 79.16 & 86.61\\
MS Decision-1 & 82.12 & 85.175 & 86.280 & 89.71 & 90.43 & 78.65 & 86.16\\
SII-Decision-27B & 80.59 & 84.485 & 85.670 & 87.43 & 93.97 & 79.58 & 84.89\\
Jev 1.13.0 & 85.47 & 83.950 & 86.660 & 86.86 & 92.20 & 79.56 & 84.72\\
d3-mini-4B & 80.21 & 83.670 & 86.130 & 88.57 & 88.65 & 76.67 & 84.09\\
start-lux-4b & 79.92 & 86.735 & 86.280 & 88.29 & 79.79 & 76.46 & 83.71\\
OpenJev-27B & 77.92 & 82.495 & 86.130 & 86.86 & 94.33 & 63.09 & 82.79\\
H2O-4B & 77.72 & 83.370 & 83.310 & 88.57 & 83.69 & 72.20 & 82.71\\
Kev-9B & 77.06 & 87.415 & 82.470 & 84.86 & 78.01 & 70.47 & 79.23\\
SII-Decision-4B & 72.47 & 80.840 & 79.575 & 86.57 & 76.24 & 72.48 & 78.66\\
OpenJev-9B & 72.18 & 77.820 & 79.500 & 86.86 & 80.50 & 59.22 & 77.83\\
NeoHorse-4B & 75.53 & 86.325 & 83.000 & 85.71 & 87.94 & 55.25 & 77.53\\
\bottomrule[.7pt]\end{tabular*}\end{adjustbox}\par\endgroup}
\vskip3pt{\parskip=0pt\fontsize{9.5}{12}\selectfont \raggedright Decision-v7 and Transfer-v4 scores are the equally weighted mean accuracies of their respective two partitions, shown to three decimal places. The final column is the equally weighted mean over all twelve evaluations in \hyperlink{tbl-d3-a}{Tables D3(a)} and \hyperlink{tbl-d3-b}{D3(b)}.\par}
\end{table}
\pdfbookmark[2]{D.3 Multi-granularity Joint Learning}{bm-sec-d-3}
\subsubsection*{\hypertarget{sec-d-3}{}D.3 Multi-granularity Joint Learning}
\begin{table}[H]\centering\hypertarget{tbl-d4}{}{\parskip=0pt\fontsize{9.5}{12}\selectfont \raggedright \textbf{Table D4. Mean Macro-F1 (\%) and differences (pp) for individual configurations and architecture groups under extraction-only and joint SFT.}\par}\vskip3pt
{\par\begingroup\centering\fontsize{9.12}{12.1}\selectfont\setlength{\tabcolsep}{2.3pt}\renewcommand{\arraystretch}{1.0}\setlength{\aboverulesep}{2.1pt}\setlength{\belowrulesep}{2.1pt}\parskip=0pt\begin{adjustbox}{max width=\linewidth}\begin{tabular*}{1\linewidth}{@{\extracolsep{\fill}}lccc@{}}\toprule[.75pt]
{\bfseries Configuration / group} & {\bfseries Extract-only} & {\bfseries Joint SFT} & {\bfseries \ensuremath{\Delta} (pp)}\\\midrule[.45pt]
UniDecision-comp & 83.00 & 81.76 & -1.24\\
UniDecision & 79.52 & 77.08 & -2.44\\
SepDecision (BIO) & 77.91 & 73.17 & -4.74\\
SepDecision & 81.40 & 73.81 & -7.59\\
\midrule[.3pt]Unified & 81.26 & 79.42 & -1.84\\
Task-specific & 79.65 & 73.49 & -6.16\\
\midrule[.3pt]Unified \ensuremath{-} Task-specific (pp) & 1.60 & 5.93 & +4.32\\
\bottomrule[.7pt]\end{tabular*}\end{adjustbox}\par\endgroup}
\vskip3pt{\parskip=0pt\fontsize{9.5}{12}\selectfont \raggedright Extract-only denotes extraction-only SFT, and \ensuremath{\Delta} is computed as joint SFT minus extraction-only SFT. The first four rows report equally weighted Macro-F1 averages over the four backbones for each configuration. Unified comprises UniDecision-comp and UniDecision; Task-specific comprises SepDecision (BIO) and SepDecision. Each group average gives equal weight to the eight combinations of its two configurations and four backbones. The final row reports Unified minus Task-specific. The group-level gap shifts by 4.32~pp, whereas the 5.15~pp result in \hyperlink{sec-4-3}{Section 4.3} refers specifically to the non-competitive IO comparison. Values are rounded after calculation.\par}
\end{table}
\begin{table}[H]\centering\hypertarget{tbl-d5}{}{\parskip=0pt\fontsize{9.5}{12}\selectfont \raggedright \textbf{Table D5. Macro-F1 (\%) and differences (pp) under extraction-only and joint SFT for each backbone and decision configuration.}\par}\vskip3pt
{\par\begingroup\centering\fontsize{9.14}{12.05}\selectfont\setlength{\tabcolsep}{2.3pt}\renewcommand{\arraystretch}{1.0}\setlength{\aboverulesep}{2.1pt}\setlength{\belowrulesep}{2.1pt}\parskip=0pt\begin{adjustbox}{max width=\linewidth}\begin{tabular*}{1\linewidth}{@{\extracolsep{\fill}}llccc@{}}\toprule[.75pt]
{\bfseries Backbone} & {\bfseries Configuration} & {\bfseries Extract-only} & {\bfseries Joint SFT} & {\bfseries \ensuremath{\Delta} (pp)}\\\midrule[.45pt]
Qwen3.5-4B & UniDecision-comp & 84.32 & 82.94 & -1.38\\
 & UniDecision & 79.31 & 80.13 & +0.82\\
 & SepDecision (BIO) & 78.96 & 77.39 & -1.57\\
 & SepDecision & 82.44 & 77.57 & -4.87\\
\midrule[.3pt]Qwen3.5-9B & UniDecision-comp & 84.58 & 83.55 & -1.03\\
 & UniDecision & 80.29 & 76.99 & -3.30\\
 & SepDecision (BIO) & 78.52 & 69.56 & -8.96\\
 & SepDecision & 79.63 & 68.61 & -11.02\\
\midrule[.3pt]Qwen3.5-27B & UniDecision-comp & 85.69 & 85.20 & -0.49\\
 & UniDecision & 85.13 & 84.02 & -1.11\\
 & SepDecision (BIO) & 84.52 & 82.35 & -2.17\\
 & SepDecision & 85.29 & 82.10 & -3.19\\
\midrule[.3pt]Ling-3.0-Tiny & UniDecision-comp & 77.39 & 75.33 & -2.06\\
 & UniDecision & 73.34 & 67.19 & -6.15\\
 & SepDecision (BIO) & 69.62 & 63.38 & -6.24\\
 & SepDecision & 78.24 & 66.97 & -11.27\\
\bottomrule[.7pt]\end{tabular*}\end{adjustbox}\par\endgroup}
\vskip3pt{\parskip=0pt\fontsize{9.5}{12}\selectfont \raggedright Extract-only denotes extraction-only SFT, and \ensuremath{\Delta} is computed as joint SFT minus extraction-only SFT. For each backbone and configuration, the two training settings start from the same initial model.\par}
\end{table}
\hyperlink{fig-d1}{Figure D1(a)} shows the performance of each configuration in the two training conditions. \hyperlink{fig-d1}{Figure D1(b)} and \hyperlink{fig-d1}{(c)} compare the two architecture groups and the two non-competitive IO configurations, respectively. Relative to extraction-only SFT, joint SFT increases the Macro-F1 difference between UniDecision and SepDecision by 5.69, 7.72, 2.08, and 5.12~pp on 4B, 9B, 27B, and Tiny, respectively. On Tiny, jointly trained UniDecision achieves 0.22~pp higher Macro-F1 but 1.35~pp lower Micro-F1 than SepDecision (\hyperlink{tbl-2}{Table 2}).\par
\begin{figure}[H]\centering\hypertarget{fig-d1}{}\includegraphics[width=0.985\linewidth,height=0.79\textheight,keepaspectratio]{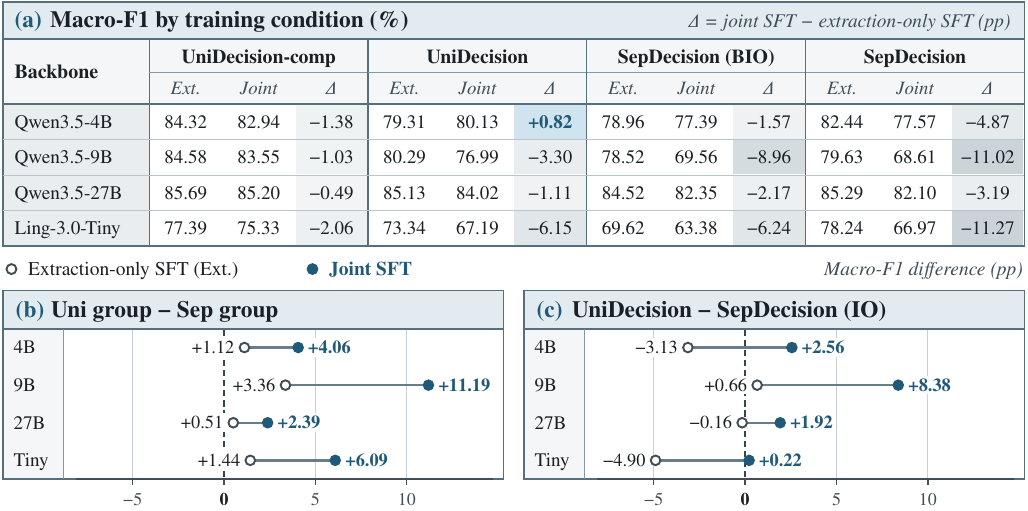}\par\vskip4pt
{\parskip=0pt\fontsize{9.5}{12}\selectfont \raggedright \textbf{Figure D1.} Macro-F1 and architecture differences under extraction-only and joint SFT. (a) Each cell reports Macro-F1 (\%) for extraction-only SFT (Ext.) and joint SFT (Joint), followed by their difference (Joint minus Ext.). (b) Within the same backbone and training condition, the mean of UniDecision-comp and UniDecision minus the mean of SepDecision (BIO) and SepDecision. (c) The difference for non-competitive IO configurations only, calculated as UniDecision minus SepDecision, consistent with \hyperlink{fig-8}{Figure 8}. All differences are in percentage points.\par}\end{figure}
\pdfbookmark[2]{D.4 Structured Decision Post-Training}{bm-sec-d-4}
\subsubsection*{\hypertarget{sec-d-4}{}D.4 Structured Decision Post-Training}
\hyperlink{tbl-d6-a}{Tables D6(a)}–\hyperlink{tbl-d6-b}{(b)} report stage-wise results for the eight configurations and gains from full SDPT relative to joint SFT; \hyperlink{fig-d2}{Figure D2} shows changes between successive stages. Per-benchmark extraction and single-choice results for 4B are in \hyperlink{tbl-d7}{Tables D7} and \hyperlink{tbl-d8}{D8}, and the corresponding results for Tiny are in \hyperlink{tbl-d9}{Tables D9} and \hyperlink{tbl-d10}{D10}.\par
\begin{table}[H]\centering\hypertarget{tbl-d6-a}{}{\parskip=0pt\fontsize{9.5}{12}\selectfont \raggedright \textbf{Table D6(a). Stage-wise information extraction performance (\%) and gains (pp) from full SDPT relative to joint SFT.}\par}\vskip3pt
{\par\begingroup\centering\fontsize{8.65}{12.6}\selectfont\setlength{\tabcolsep}{2.3pt}\renewcommand{\arraystretch}{1.0}\setlength{\aboverulesep}{2.1pt}\setlength{\belowrulesep}{2.1pt}\parskip=0pt\begin{adjustbox}{max width=\linewidth}\begin{tabular*}{1\linewidth}{@{\extracolsep{\fill}}ll!{\hspace{4pt}}cc!{\hspace{4pt}}cc!{\hspace{4pt}}cc!{\hspace{4pt}}cc@{}}\toprule[.75pt]\multicolumn{2}{c}{\bfseries } & \multicolumn{2}{c}{\bfseries SFT} & \multicolumn{2}{c}{\bfseries +RL} & \multicolumn{2}{c}{\bfseries +SDPT} & \multicolumn{2}{c}{\bfseries \ensuremath{\Delta} SDPT (pp)}\\\cmidrule(lr){3-4}\cmidrule(lr){5-6}\cmidrule(lr){7-8}\cmidrule(lr){9-10}
{\bfseries Backbone} & {\bfseries Configuration} & {\bfseries Macro} & {\bfseries Micro} & {\bfseries Macro} & {\bfseries Micro} & {\bfseries Macro} & {\bfseries Micro} & {\bfseries Macro} & {\bfseries Micro}\\\midrule[.45pt]
Qwen3.5-4B & UniDecision-comp & 82.94 & 77.43 & 83.24 & 77.85 & 83.52 & 79.55 & +0.58 & +2.12\\
 & UniDecision & 80.13 & 76.93 & 81.64 & 78.40 & 83.08 & 81.17 & +2.95 & +4.24\\
 & SepDecision (BIO) & 77.39 & 74.76 & 79.84 & 76.18 & 80.38 & 78.26 & +2.99 & +3.50\\
 & SepDecision & 77.57 & 74.98 & 78.20 & 75.46 & 80.14 & 78.42 & +2.57 & +3.44\\
\midrule[.3pt]Ling-3.0-Tiny & UniDecision-comp & 75.33 & 73.10 & 78.00 & 73.31 & 79.25 & 77.15 & +3.92 & +4.05\\
 & UniDecision & 67.19 & 67.35 & 69.49 & 68.63 & 71.06 & 70.31 & +3.87 & +2.96\\
 & SepDecision (BIO) & 63.38 & 66.86 & 65.98 & 67.89 & 68.50 & 69.04 & +5.12 & +2.18\\
 & SepDecision & 66.97 & 68.70 & 68.31 & 68.83 & 70.91 & 70.28 & +3.94 & +1.58\\
\bottomrule[.7pt]\end{tabular*}\end{adjustbox}\par\endgroup}
\vskip3pt{\parskip=0pt\fontsize{9.5}{12}\selectfont \raggedright SFT denotes the score after joint supervised fine-tuning, +RL the score after reward-guided optimization, and +SDPT the final score after distillation of the RL model.\par}
\end{table}
\begin{table}[H]\centering\hypertarget{tbl-d6-b}{}{\parskip=0pt\fontsize{9.5}{12}\selectfont \raggedright \textbf{Table D6(b). Stage-wise mean accuracy (\%) over the twelve single-choice evaluations and gains (pp) from full SDPT relative to joint SFT.}\par}\vskip3pt
{\par\begingroup\centering\fontsize{9.05}{12.5}\selectfont\setlength{\tabcolsep}{2.3pt}\renewcommand{\arraystretch}{1.0}\setlength{\aboverulesep}{2.1pt}\setlength{\belowrulesep}{2.1pt}\parskip=0pt\begin{adjustbox}{max width=\linewidth}\begin{tabular*}{1\linewidth}{@{\extracolsep{\fill}}llcccc@{}}\toprule[.75pt]
{\bfseries Backbone} & {\bfseries Configuration} & {\bfseries SFT} & {\bfseries +RL} & {\bfseries +SDPT} & {\bfseries \ensuremath{\Delta} SDPT (pp)}\\\midrule[.45pt]
Qwen3.5-4B & UniDecision-comp & 82.44 & 82.70 & 83.11 & +0.67\\
 & UniDecision & 82.60 & 82.31 & 82.89 & +0.29\\
 & SepDecision (BIO) & 82.59 & 82.98 & 83.43 & +0.84\\
 & SepDecision & 82.52 & 82.64 & 83.40 & +0.88\\
\midrule[.3pt]Ling-3.0-Tiny & UniDecision-comp & 84.82 & 84.83 & 85.02 & +0.20\\
 & UniDecision & 84.85 & 84.87 & 85.46 & +0.61\\
 & SepDecision (BIO) & 84.95 & 84.95 & 85.20 & +0.25\\
 & SepDecision & 85.31 & 85.22 & 86.12 & +0.81\\
\bottomrule[.7pt]\end{tabular*}\end{adjustbox}\par\endgroup}
\end{table}
\begin{figure}[H]\centering\hypertarget{fig-d2}{}\includegraphics[width=1\linewidth,height=0.79\textheight,keepaspectratio]{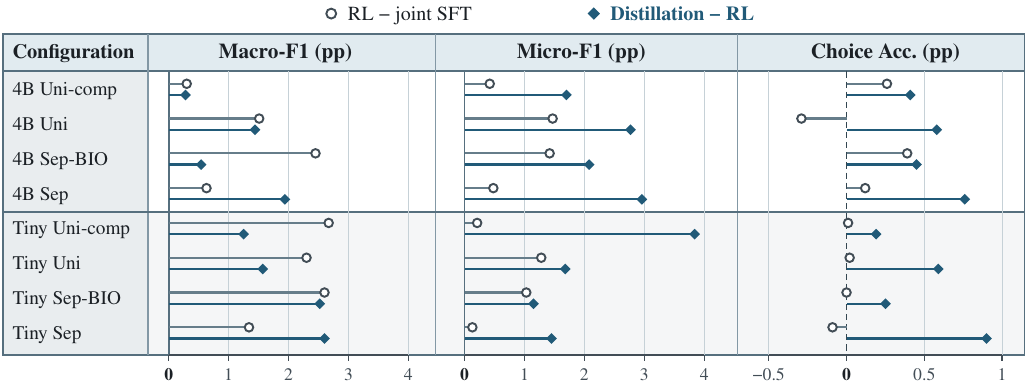}\par\vskip4pt
{\parskip=0pt\fontsize{9.5}{12}\selectfont \raggedright \textbf{Figure D2.} Changes (pp) in extraction Macro-F1, extraction Micro-F1, and mean single-choice accuracy for the eight configurations at both post-training stages. RL is measured relative to joint SFT; distillation is measured relative to RL.\par}\end{figure}
\begin{table}[H]\centering\hypertarget{tbl-d7}{}{\parskip=0pt\fontsize{9.5}{12}\selectfont \raggedright \textbf{Table D7. Strict span F1 and cross-benchmark aggregate results (\%) for Qwen3.5-4B at each training stage.}\par}\vskip3pt
{\par\begingroup\centering\fontsize{8.95}{13.8}\selectfont\setlength{\tabcolsep}{1.75pt}\renewcommand{\arraystretch}{1.0}\setlength{\aboverulesep}{2.1pt}\setlength{\belowrulesep}{2.1pt}\parskip=0pt\begin{adjustbox}{max width=\linewidth}\begin{tabular*}{1\linewidth}{@{\extracolsep{\fill}}l!{\hspace{3.75pt}}ccc!{\hspace{3.75pt}}ccc!{\hspace{3.75pt}}ccc!{\hspace{3.75pt}}ccc@{}}\toprule[.75pt]\multicolumn{1}{c}{\bfseries } & \multicolumn{3}{c}{\bfseries Uni-comp} & \multicolumn{3}{c}{\bfseries Uni} & \multicolumn{3}{c}{\bfseries Sep-BIO} & \multicolumn{3}{c}{\bfseries Sep}\\\cmidrule(lr){2-4}\cmidrule(lr){5-7}\cmidrule(lr){8-10}\cmidrule(lr){11-13}
{\bfseries Benchmark} & {\bfseries SFT} & {\bfseries +RL} & {\bfseries +SDPT} & {\bfseries SFT} & {\bfseries +RL} & {\bfseries +SDPT} & {\bfseries SFT} & {\bfseries +RL} & {\bfseries +SDPT} & {\bfseries SFT} & {\bfseries +RL} & {\bfseries +SDPT}\\\midrule[.45pt]
SGD & 73.92 & 74.79 & 74.08 & 75.03 & 76.49 & 79.34 & 73.07 & 74.09 & 75.66 & 73.37 & 73.80 & 74.53\\
ATIS & 93.74 & 93.77 & 94.06 & 89.41 & 91.28 & 92.50 & 83.50 & 86.62 & 91.24 & 83.39 & 84.15 & 87.13\\
SNIPS & 91.27 & 91.81 & 91.90 & 88.24 & 89.66 & 89.51 & 83.64 & 87.56 & 89.91 & 85.74 & 86.24 & 87.29\\
FinSlot & 89.42 & 89.77 & 89.97 & 86.50 & 88.17 & 87.02 & 85.50 & 86.16 & 85.56 & 84.45 & 85.76 & 88.08\\
MASSIVE-en & 75.71 & 75.84 & 75.94 & 72.55 & 73.95 & 78.22 & 68.21 & 72.33 & 72.22 & 68.75 & 69.54 & 71.55\\
MASSIVE-zh & 86.81 & 87.03 & 87.57 & 81.68 & 82.49 & 84.58 & 77.84 & 80.70 & 78.18 & 78.31 & 78.16 & 81.89\\
DuEE & 55.69 & 55.99 & 56.79 & 54.64 & 56.91 & 58.32 & 54.01 & 58.32 & 56.15 & 52.87 & 52.61 & 55.49\\
CATSLU & 88.14 & 88.36 & 89.31 & 83.72 & 85.46 & 85.88 & 82.33 & 84.59 & 84.99 & 82.59 & 84.03 & 86.58\\
CATSLU-ASR & 86.86 & 86.99 & 87.23 & 83.12 & 84.58 & 87.13 & 81.23 & 83.29 & 84.05 & 81.71 & 83.03 & 83.41\\
RiSAWOZ-ID & 87.87 & 88.02 & 88.36 & 86.38 & 87.43 & 88.25 & 84.60 & 84.71 & 85.88 & 84.48 & 84.65 & 85.47\\
\midrule[.3pt]Macro-F1 & 82.94 & 83.24 & 83.52 & 80.13 & 81.64 & 83.08 & 77.39 & 79.84 & 80.38 & 77.57 & 78.20 & 80.14\\
Micro-F1 & 77.43 & 77.85 & 79.55 & 76.93 & 78.40 & 81.17 & 74.76 & 76.18 & 78.26 & 74.98 & 75.46 & 78.42\\
\bottomrule[.7pt]\end{tabular*}\end{adjustbox}\par\endgroup}
\vskip3pt{\parskip=0pt\fontsize{9.5}{12}\selectfont \raggedright Uni-comp, Uni, Sep-BIO, and Sep denote UniDecision-comp, UniDecision, SepDecision (BIO), and SepDecision, respectively. SFT, +RL, and +SDPT denote the scores after joint SFT, reward optimization, and subsequent distillation, respectively.\par}
\end{table}
\begin{table}[H]\centering\hypertarget{tbl-d8}{}{\parskip=0pt\fontsize{9.5}{12}\selectfont \raggedright \textbf{Table D8. Per-benchmark single-choice accuracy and the equally weighted mean over twelve evaluations (\%) for Qwen3.5-4B at each training stage.}\par}\vskip3pt
{\par\begingroup\centering\fontsize{8.95}{13.8}\selectfont\setlength{\tabcolsep}{1.75pt}\renewcommand{\arraystretch}{1.0}\setlength{\aboverulesep}{2.1pt}\setlength{\belowrulesep}{2.1pt}\parskip=0pt\begin{adjustbox}{max width=\linewidth}\begin{tabular*}{1\linewidth}{@{\extracolsep{\fill}}l!{\hspace{3.75pt}}ccc!{\hspace{3.75pt}}ccc!{\hspace{3.75pt}}ccc!{\hspace{3.75pt}}ccc@{}}\toprule[.75pt]\multicolumn{1}{c}{\bfseries } & \multicolumn{3}{c}{\bfseries Uni-comp} & \multicolumn{3}{c}{\bfseries Uni} & \multicolumn{3}{c}{\bfseries Sep-BIO} & \multicolumn{3}{c}{\bfseries Sep}\\\cmidrule(lr){2-4}\cmidrule(lr){5-7}\cmidrule(lr){8-10}\cmidrule(lr){11-13}
{\bfseries Benchmark} & {\bfseries SFT} & {\bfseries +RL} & {\bfseries +SDPT} & {\bfseries SFT} & {\bfseries +RL} & {\bfseries +SDPT} & {\bfseries SFT} & {\bfseries +RL} & {\bfseries +SDPT} & {\bfseries SFT} & {\bfseries +RL} & {\bfseries +SDPT}\\\midrule[.45pt]
SemIf-144 & 91.67 & 91.67 & 91.67 & 91.67 & 91.67 & 92.36 & 93.06 & 93.06 & 93.06 & 91.67 & 92.36 & 92.36\\
Scienthoon-pooled & 72.05 & 71.94 & 71.71 & 76.52 & 76.63 & 76.52 & 75.49 & 75.72 & 75.26 & 75.95 & 76.17 & 76.17\\
WANLI-256 & 71.48 & 72.27 & 71.48 & 71.48 & 71.09 & 71.88 & 69.14 & 70.31 & 72.31 & 69.92 & 69.92 & 69.92\\
TypeSafe-102 & 89.22 & 89.22 & 89.22 & 85.29 & 85.29 & 85.29 & 88.24 & 90.20 & 91.26 & 88.24 & 88.24 & 88.24\\
JevBench-231 & 87.01 & 86.15 & 88.58 & 88.31 & 87.88 & 87.88 & 86.58 & 86.58 & 87.45 & 89.18 & 89.61 & 89.18\\
BANKING77-3080 & 90.16 & 90.16 & 92.23 & 85.45 & 83.57 & 89.09 & 84.94 & 88.93 & 89.06 & 81.79 & 80.91 & 89.48\\
Transfer-v9 & 75.00 & 78.59 & 78.49 & 79.64 & 79.54 & 80.02 & 78.39 & 78.49 & 78.78 & 79.06 & 79.25 & 80.02\\
Decision-v7 & 86.40 & 86.40 & 86.32 & 85.38 & 85.06 & 85.30 & 85.20 & 85.21 & 85.17 & 85.30 & 85.51 & 85.47\\
Transfer-v4 & 80.95 & 80.95 & 81.02 & 81.94 & 82.09 & 81.71 & 81.02 & 80.26 & 80.49 & 82.47 & 82.63 & 82.78\\
MASSIVE-en & 82.29 & 82.29 & 83.71 & 82.86 & 82.57 & 82.29 & 85.14 & 84.29 & 84.86 & 82.57 & 82.86 & 82.57\\
Nimble-282 & 90.43 & 90.07 & 90.43 & 90.07 & 89.72 & 89.72 & 90.07 & 89.01 & 89.72 & 90.43 & 90.43 & 90.78\\
JEVal & 72.62 & 72.69 & 72.49 & 72.63 & 72.64 & 72.62 & 73.76 & 73.71 & 73.76 & 73.60 & 73.76 & 73.80\\
\midrule[.3pt]Mean Acc. & 82.44 & 82.70 & 83.11 & 82.60 & 82.31 & 82.89 & 82.59 & 82.98 & 83.43 & 82.52 & 82.64 & 83.40\\
\bottomrule[.7pt]\end{tabular*}\end{adjustbox}\par\endgroup}
\vskip3pt{\parskip=0pt\fontsize{9.5}{12}\selectfont \raggedright Configuration and training-stage abbreviations follow \hyperlink{tbl-d7}{Table D7}.\par}
\end{table}
\begin{table}[H]\centering\hypertarget{tbl-d9}{}{\parskip=0pt\fontsize{9.5}{12}\selectfont \raggedright \textbf{Table D9. Strict span F1 and cross-benchmark aggregate results (\%) for Ling-3.0-Tiny at each training stage.}\par}\vskip3pt
{\par\begingroup\centering\fontsize{8.95}{13.15}\selectfont\setlength{\tabcolsep}{1.75pt}\renewcommand{\arraystretch}{1.0}\setlength{\aboverulesep}{2.1pt}\setlength{\belowrulesep}{2.1pt}\parskip=0pt\begin{adjustbox}{max width=\linewidth}\begin{tabular*}{1\linewidth}{@{\extracolsep{\fill}}l!{\hspace{3.75pt}}ccc!{\hspace{3.75pt}}ccc!{\hspace{3.75pt}}ccc!{\hspace{3.75pt}}ccc@{}}\toprule[.75pt]\multicolumn{1}{c}{\bfseries } & \multicolumn{3}{c}{\bfseries Uni-comp} & \multicolumn{3}{c}{\bfseries Uni} & \multicolumn{3}{c}{\bfseries Sep-BIO} & \multicolumn{3}{c}{\bfseries Sep}\\\cmidrule(lr){2-4}\cmidrule(lr){5-7}\cmidrule(lr){8-10}\cmidrule(lr){11-13}
{\bfseries Benchmark} & {\bfseries SFT} & {\bfseries +RL} & {\bfseries +SDPT} & {\bfseries SFT} & {\bfseries +RL} & {\bfseries +SDPT} & {\bfseries SFT} & {\bfseries +RL} & {\bfseries +SDPT} & {\bfseries SFT} & {\bfseries +RL} & {\bfseries +SDPT}\\\midrule[.45pt]
SGD & 71.64 & 70.56 & 74.82 & 67.02 & 67.85 & 68.21 & 68.01 & 68.32 & 69.06 & 68.83 & 68.50 & 69.84\\
ATIS & 86.59 & 88.90 & 89.24 & 67.87 & 69.72 & 75.58 & 60.77 & 63.32 & 66.76 & 69.32 & 68.12 & 72.67\\
SNIPS & 81.99 & 83.27 & 85.50 & 70.94 & 73.37 & 73.93 & 61.59 & 65.48 & 67.74 & 66.70 & 69.12 & 74.95\\
FinSlot & 81.05 & 85.24 & 81.84 & 73.86 & 77.16 & 74.66 & 70.07 & 73.73 & 77.91 & 70.24 & 74.90 & 75.67\\
MASSIVE-en & 69.24 & 73.59 & 72.36 & 62.84 & 65.34 & 67.70 & 59.76 & 61.54 & 65.72 & 61.84 & 63.71 & 65.62\\
MASSIVE-zh & 78.96 & 82.27 & 84.64 & 71.01 & 72.00 & 72.61 & 68.96 & 69.76 & 70.84 & 71.78 & 71.81 & 72.39\\
DuEE & 47.46 & 50.82 & 54.21 & 37.84 & 41.51 & 44.31 & 39.30 & 41.11 & 42.81 & 38.54 & 41.26 & 43.73\\
CATSLU & 79.63 & 82.65 & 82.68 & 74.17 & 75.81 & 77.98 & 65.72 & 71.55 & 74.53 & 73.32 & 74.74 & 76.91\\
CATSLU-ASR & 80.37 & 82.20 & 84.38 & 74.52 & 75.94 & 77.27 & 66.31 & 71.74 & 74.46 & 73.44 & 74.46 & 77.45\\
RiSAWOZ-ID & 76.32 & 80.47 & 82.80 & 71.84 & 76.21 & 78.36 & 73.33 & 73.20 & 75.13 & 75.71 & 76.50 & 79.82\\
\midrule[.3pt]Macro-F1 & 75.33 & 78.00 & 79.25 & 67.19 & 69.49 & 71.06 & 63.38 & 65.98 & 68.50 & 66.97 & 68.31 & 70.91\\
Micro-F1 & 73.10 & 73.31 & 77.15 & 67.35 & 68.63 & 70.31 & 66.86 & 67.89 & 69.04 & 68.70 & 68.83 & 70.28\\
\bottomrule[.7pt]\end{tabular*}\end{adjustbox}\par\endgroup}
\vskip3pt{\parskip=0pt\fontsize{9.5}{12}\selectfont \raggedright Uni-comp, Uni, Sep-BIO, and Sep denote UniDecision-comp, UniDecision, SepDecision (BIO), and SepDecision, respectively. SFT, +RL, and +SDPT denote the scores after joint SFT, reward optimization, and subsequent distillation, respectively.\par}
\end{table}
\begin{table}[H]\centering\hypertarget{tbl-d10}{}{\parskip=0pt\fontsize{9.5}{12}\selectfont \raggedright \textbf{Table D10. Per-benchmark single-choice accuracy and the equally weighted mean over twelve evaluations (\%) for Ling-3.0-Tiny at each training stage.}\par}\vskip3pt
{\par\begingroup\centering\fontsize{8.95}{13.15}\selectfont\setlength{\tabcolsep}{1.75pt}\renewcommand{\arraystretch}{1.0}\setlength{\aboverulesep}{2.1pt}\setlength{\belowrulesep}{2.1pt}\parskip=0pt\begin{adjustbox}{max width=\linewidth}\begin{tabular*}{1\linewidth}{@{\extracolsep{\fill}}l!{\hspace{3.75pt}}ccc!{\hspace{3.75pt}}ccc!{\hspace{3.75pt}}ccc!{\hspace{3.75pt}}ccc@{}}\toprule[.75pt]\multicolumn{1}{c}{\bfseries } & \multicolumn{3}{c}{\bfseries Uni-comp} & \multicolumn{3}{c}{\bfseries Uni} & \multicolumn{3}{c}{\bfseries Sep-BIO} & \multicolumn{3}{c}{\bfseries Sep}\\\cmidrule(lr){2-4}\cmidrule(lr){5-7}\cmidrule(lr){8-10}\cmidrule(lr){11-13}
{\bfseries Benchmark} & {\bfseries SFT} & {\bfseries +RL} & {\bfseries +SDPT} & {\bfseries SFT} & {\bfseries +RL} & {\bfseries +SDPT} & {\bfseries SFT} & {\bfseries +RL} & {\bfseries +SDPT} & {\bfseries SFT} & {\bfseries +RL} & {\bfseries +SDPT}\\\midrule[.45pt]
SemIf-144 & 90.97 & 92.36 & 91.67 & 90.97 & 90.28 & 90.97 & 91.67 & 92.36 & 92.36 & 90.97 & 91.67 & 92.36\\
Scienthoon-pooled & 73.77 & 73.88 & 74.34 & 73.88 & 73.54 & 74.34 & 73.65 & 73.65 & 73.77 & 74.46 & 73.28 & 76.17\\
WANLI-256 & 71.88 & 72.66 & 72.27 & 72.66 & 73.83 & 74.88 & 70.70 & 69.92 & 72.66 & 70.70 & 69.53 & 73.31\\
TypeSafe-102 & 77.45 & 76.47 & 78.43 & 79.41 & 79.41 & 79.41 & 77.45 & 78.43 & 78.43 & 81.37 & 82.39 & 88.24\\
JevBench-231 & 90.48 & 91.34 & 91.34 & 90.48 & 90.48 & 90.48 & 93.51 & 93.07 & 93.07 & 92.64 & 93.07 & 89.18\\
BANKING77-3080 & 93.64 & 93.83 & 93.73 & 93.18 & 93.34 & 93.54 & 93.25 & 93.31 & 93.34 & 93.38 & 93.44 & 93.45\\
Transfer-v9 & 80.11 & 79.35 & 79.16 & 79.92 & 79.92 & 79.54 & 80.21 & 79.64 & 79.92 & 80.50 & 81.11 & 81.99\\
Decision-v7 & 84.76 & 84.76 & 84.84 & 84.35 & 84.26 & 84.10 & 83.58 & 83.53 & 83.75 & 84.05 & 83.38 & 85.59\\
Transfer-v4 & 83.54 & 83.62 & 83.08 & 82.93 & 82.39 & 84.10 & 82.63 & 82.93 & 82.93 & 83.84 & 83.54 & 82.62\\
MASSIVE-en & 84.86 & 84.00 & 85.43 & 85.14 & 85.14 & 87.14 & 85.71 & 85.43 & 85.14 & 84.00 & 83.71 & 82.00\\
Nimble-282 & 89.72 & 89.01 & 89.36 & 88.65 & 89.01 & 90.36 & 90.07 & 90.07 & 90.07 & 90.78 & 90.43 & 90.78\\
JEVal & 96.64 & 96.64 & 96.54 & 96.65 & 96.78 & 96.71 & 97.00 & 97.00 & 96.98 & 97.05 & 97.13 & 97.69\\
\midrule[.3pt]Mean Acc. & 84.82 & 84.83 & 85.02 & 84.85 & 84.87 & 85.46 & 84.95 & 84.95 & 85.20 & 85.31 & 85.22 & 86.12\\
\bottomrule[.7pt]\end{tabular*}\end{adjustbox}\par\endgroup}
\vskip3pt{\parskip=0pt\fontsize{9.5}{12}\selectfont \raggedright Configuration and training-stage abbreviations follow \hyperlink{tbl-d9}{Table D9}.\par}
\end{table}
\begin{figure}[H]\centering\hypertarget{fig-d3}{}\includegraphics[width=0.968\linewidth,height=0.79\textheight,keepaspectratio]{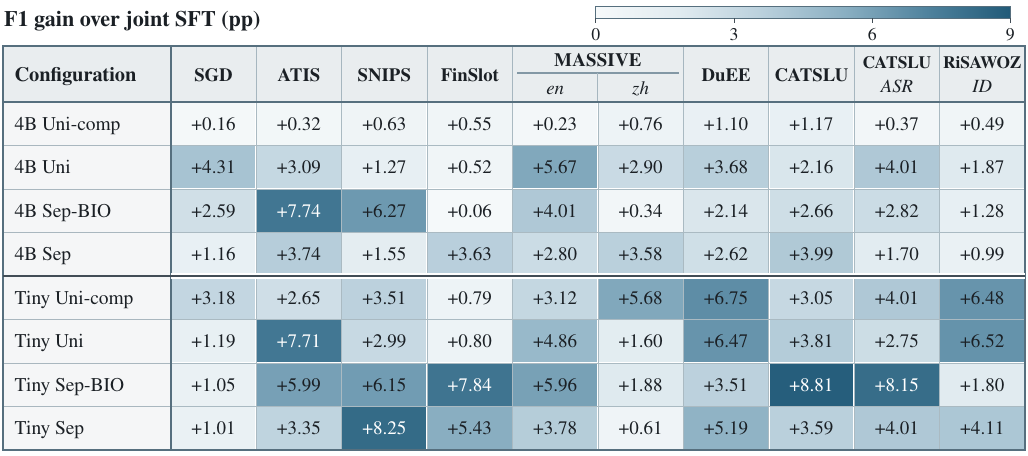}\par\vskip4pt
{\parskip=0pt\fontsize{9.5}{12}\selectfont \raggedright \textbf{Figure D3.} Strict span F1 gains (pp) from full SDPT relative to joint SFT. All eight configurations improve on each of the ten extraction benchmarks; the 80 gains range from 0.06 to 8.81~pp.\par}\end{figure}
At the individual stages, 74 of 80 comparisons improve after RL relative to joint SFT, and 70 improve after subsequent distillation relative to RL (\hyperlink{tbl-d7}{Tables D7} and \hyperlink{tbl-d9}{D9}). For example, the FinSlot F1 of 4B SepDecision (BIO) increases from 85.50 to 86.16 after RL, then falls to 85.56 after distillation, remaining above the joint SFT baseline.\par
\begin{table}[H]\centering\hypertarget{tbl-d11}{}{\parskip=0pt\fontsize{9.5}{12}\selectfont \raggedright \textbf{Table D11. Mean gains for the two decision architectures and all configurations (full SDPT relative to joint SFT, in pp).}\par}\vskip3pt
{\par\begingroup\centering\fontsize{9.1}{12.2}\selectfont\setlength{\tabcolsep}{2.3pt}\renewcommand{\arraystretch}{1.0}\setlength{\aboverulesep}{2.1pt}\setlength{\belowrulesep}{2.1pt}\parskip=0pt\begin{adjustbox}{max width=\linewidth}\begin{tabular*}{1\linewidth}{@{\extracolsep{\fill}}lccc@{}}\toprule[.75pt]
{\bfseries Decision group} & {\bfseries Macro-F1} & {\bfseries Micro-F1} & {\bfseries Mean Acc.}\\\midrule[.45pt]
Unified & +2.83 & +3.34 & +0.44\\
Task-specific & +3.65 & +2.68 & +0.70\\
\midrule[.3pt]All configurations & +3.24 & +3.01 & +0.57\\
\bottomrule[.7pt]\end{tabular*}\end{adjustbox}\par\endgroup}
\end{table}
Unified comprises UniDecision-comp and UniDecision; Task-specific comprises SepDecision (BIO) and SepDecision. Each group gives equal weight to its four combinations of two backbones (4B and Tiny) and two configurations. The last row gives the equally weighted mean across all eight combinations.\par
Both groups improve on the extraction metrics and mean single-choice accuracy. The two Tiny task-specific configurations use a different extraction reward from the remaining configurations (\hyperlink{sec-b}{Appendix B}). Averaging equally across the four configurations for each backbone (\hyperlink{tbl-d6-a}{Table D6(a)}), Tiny exhibits a larger Macro-F1 gain than 4B (4.21 versus 2.27~pp), whereas 4B shows greater gains in Micro-F1 and single-choice accuracy (3.33 versus 2.69~pp and 0.67 versus 0.47~pp, respectively).\par
Relative to their respective extraction-only models (\hyperlink{fig-d4}{Figure D4}), 4B UniDecision is already ahead after joint SFT, while 4B SepDecision (BIO) and Tiny UniDecision-comp overtake their extraction-only counterparts following RL. All three retain their Macro-F1 advantage after distillation.\par
\begin{figure}[H]\centering\hypertarget{fig-d4}{}\includegraphics[width=0.99\linewidth,height=0.79\textheight,keepaspectratio]{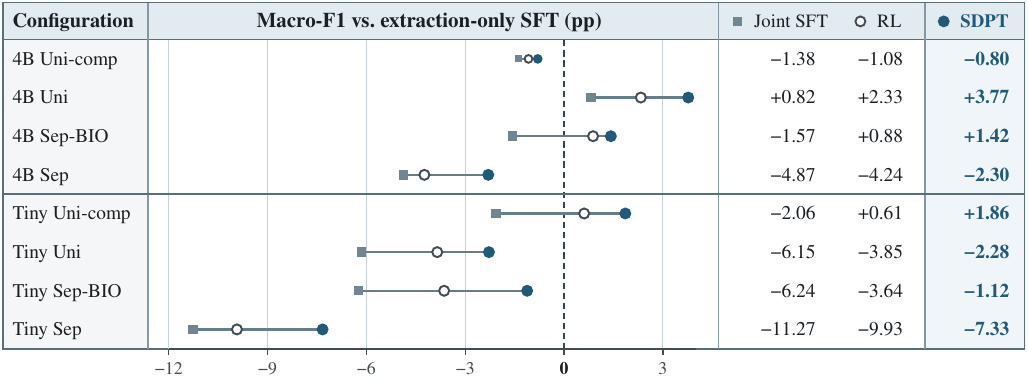}\par\vskip4pt
{\parskip=0pt\fontsize{9.5}{12}\selectfont \raggedright \textbf{Figure D4.} Macro-F1 differences (pp) for joint SFT, RL, and full SDPT relative to independently trained extraction-only SFT models. Positive values indicate improvements over the corresponding extraction-only model.\par}\end{figure}
\pdfbookmark[2]{D.5 Sensitivity of Single-choice Gains to Benchmark Composition}{bm-sec-d-5}
\subsubsection*{\hypertarget{sec-d-5}{}D.5 Sensitivity of Single-choice Gains to Benchmark Composition}
Based on the mean accuracies in \hyperlink{tbl-d6-b}{Table D6(b)}, five configurations improve after RL, one remains unchanged, and two decline. Subsequent distillation improves all eight. Of the 96 per-benchmark comparisons between full SDPT and joint SFT, 52 improve, 17 remain unchanged, and 27 decline. BANKING77-3080 is the only single-choice benchmark on which all eight configurations improve.\par
We omit each of the twelve benchmarks in turn and calculate the average gain relative to joint SFT over the remaining eleven. This produces twelve leave-one-out mean gains per configuration (\hyperlink{tbl-d12}{Table D12}).\par
\begin{table}[H]\centering\hypertarget{tbl-d12}{}{\parskip=0pt\fontsize{9.5}{12}\selectfont \raggedright \textbf{Table D12. Changes in single-choice accuracy after full SDPT relative to joint SFT and mean gains with each benchmark excluded in turn (pp).}\par}\vskip3pt
{\par\begingroup\centering\fontsize{8.55}{12.6}\selectfont\setlength{\tabcolsep}{1.8pt}\renewcommand{\arraystretch}{1.0}\setlength{\aboverulesep}{2.1pt}\setlength{\belowrulesep}{2.1pt}\parskip=0pt\begin{adjustbox}{max width=\linewidth}\begin{tabular*}{1\linewidth}{@{\extracolsep{\fill}}ll!{\hspace{2.5pt}}ccc!{\hspace{2.5pt}}c!{\hspace{2.5pt}}ccc@{}}\toprule[.75pt]
{\bfseries Backbone} & {\bfseries Configuration} & {\bfseries \ensuremath{\Delta} Acc.} & {\bfseries \ensuremath{\Delta} BANKING77} & {\bfseries \ensuremath{\Delta} Other 11} & {\bfseries Up/Tie/Down} & {\bfseries Min.} & {\bfseries Max.} & {\bfseries Positive}\\\midrule[.45pt]
Qwen3.5-4B & UniDecision-comp & +0.67 & +2.07 & +0.55 & 5/4/3 & +0.416 & +0.765 & 12/12\\
 & UniDecision & +0.29 & +3.64 & -0.02 & 4/2/6 & -0.018 & +0.365 & 11/12\\
 & SepDecision (BIO) & +0.84 & +4.12 & +0.55 & 5/2/5 & +0.548 & +0.971 & 12/12\\
 & SepDecision & +0.88 & +7.69 & +0.26 & 8/4/0 & +0.264 & +0.963 & 12/12\\
\midrule[.3pt]Ling-3.0-Tiny & UniDecision-comp & +0.20 & +0.09 & +0.21 & 8/0/4 & +0.126 & +0.302 & 12/12\\
 & UniDecision & +0.61 & +0.36 & +0.64 & 7/3/2 & +0.466 & +0.703 & 12/12\\
 & SepDecision (BIO) & +0.25 & +0.09 & +0.26 & 7/1/4 & +0.094 & +0.324 & 12/12\\
 & SepDecision & +0.81 & +0.07 & +0.87 & 8/1/3 & +0.252 & +1.191 & 12/12\\
\bottomrule[.7pt]\end{tabular*}\end{adjustbox}\par\endgroup}
\vskip3pt{\parskip=0pt\fontsize{9.5}{12}\selectfont \raggedright \ensuremath{\Delta} Acc. is the difference in mean accuracy between full SDPT and joint SFT in \hyperlink{tbl-d6-b}{Table D6(b)}. All other statistics are calculated from the scores in \hyperlink{tbl-d8}{Tables D8} and \hyperlink{tbl-d10}{D10}. \ensuremath{\Delta} BANKING77 reports the gain on that benchmark; \ensuremath{\Delta} Other 11 is the mean gain over the remaining eleven. Up / Tie / Down gives the number of evaluations that improve, remain unchanged, or decline at the precision reported in the tables. Min. and Max. give the minimum and maximum of the twelve leave-one-out means, and Positive gives the proportion of these means that are positive.\par}
\end{table}
Seven configurations retain a positive mean gain over the other eleven evaluations regardless of which benchmark is excluded. The sole exception is 4B UniDecision, for which four of twelve evaluations improve, two remain unchanged, and six decline. Its BANKING77-3080 accuracy increases by 3.64~pp; excluding this benchmark changes the mean gain from +0.29~pp to \ensuremath{-}0.02~pp. Averaging equally across all eight configurations, the other eleven evaluations still show a mean gain of approximately +0.41~pp when BANKING77-3080 is excluded.\par
\end{document}